\documentclass{article}
\usepackage[dblblindworkshop, final]{neurips_2026}
\workshoptitle{Real-Time Multimodal Conversational AI}
\usepackage[utf8]{inputenc} % allow utf-8 input
\usepackage[T1]{fontenc}    % use 8-bit T1 fonts
\usepackage{hyperref}       % hyperlinks
\usepackage{url}            % simple URL typesetting
\usepackage{booktabs}       % professional-quality tables
\usepackage{amsfonts}       % blackboard math symbols
\usepackage{nicefrac}       % compact symbols for 1/2, etc.
\usepackage{microtype}      % microtypography
\usepackage{xcolor}         % colors
\usepackage{graphicx}
\usepackage{pifont}
\usepackage{subcaption}
\usepackage{amsmath}

\usepackage{tikz}
\usetikzlibrary{arrows.meta,calc,fit,positioning}

\definecolor{navy}{HTML}{21324D}
\definecolor{slate}{HTML}{66768C}
\definecolor{border}{HTML}{B8C4D2}
\definecolor{blue}{HTML}{3976E8}
\definecolor{bluebg}{HTML}{EDF3FF}
\definecolor{purple}{HTML}{7357D5}
\definecolor{purplebg}{HTML}{F1EEFF}
\definecolor{teal}{HTML}{168D84}
\definecolor{tealbg}{HTML}{E9F8F5}
\definecolor{orange}{HTML}{D77812}
\definecolor{orangebg}{HTML}{FFF3E1}
\definecolor{green}{HTML}{27834D}
\definecolor{greenbg}{HTML}{EAF7EF}
\definecolor{red}{HTML}{C64A43}
\ifdefined\pdfmapfile\pdfmapfile{+cm.map}\fi

\title{TurnMaster: A Synthetic Spoken
Dialogue Benchmark for Voicebot
End-Of-Turn detection}

\author{%
  Camille Lavigne\thanks{The author performed the work during an internship} \\
  Orange research\\
  Cesson-Sévigné\\
  France \\
  \texttt{lavignecamille37@gmail.com} \\
  \and
  Youness Dkhissi \\
  Orange research\\
  Cesson-Sévigné\\
  France \\
  \texttt{youness.dkhissi@orange.com} \\
  \and
  Valentin Vielzeuf \\
  Orange research\\
  Cesson-Sévigné\\
  France \\
  \texttt{valentin.vielzeuf@orange.com} \\
  \and
  Antoine Caubrière \\
  Orange research\\
  Cesson-Sévigné\\
  France \\
  \texttt{antoine.caubriere@orange.com} \\
  \and
  Olivier Zhang \\
  Orange research\\
  Cesson-Sévigné\\
  France \\
  \texttt{olivier.zhang@orange.com} \\
  \and
  Jean-Emile Dartois \\
  Orange research\\
  Cesson-Sévigné\\
  France \\
  \texttt{jeanemile.dartois@orange.com} \\
}

\begin{document}
\bibliographystyle{plain}

\maketitle

\begin{abstract}
End-of-turn (EOT) detection enables real-time voicebots to respond promptly without interrupting within-turn pauses.
However, existing resources may not jointly provide scale, task-oriented structure or temporal control required for EOT research.
We introduce TurnMaster, a large-scale synthetic spoken-dialogue corpus derived from Taskmaster dialogues.
It provides synthesized user speech, reference transcripts, dialogue-level speaker consistency, speaker-disjoint splits, and controllable variants incorporating disfluencies and extended pauses.
The corpus is curated through dual-ASR validation and duration-based filtering.
We also propose a response-time-conditioned streaming Conformer-Transducer, allowing EOT behavior to be adjusted at inference time. 
Experiments show that budget-conditioned training improves the latency/cutoff trade-off over fixed-budget models, both on TurnMaster and out-of-domain EOT-Bench evaluation.
\end{abstract}

\section{Introduction}
Voice-based interfaces are increasingly used for tasks such as information retrieval, device control, scheduling, and customer support \cite{skantze2021turn}. As speech-to-speech systems become more and more able to operate in real time \cite{defossez2024moshi,barrault2023seamless}, voicebots must decide not only what to say, but also when to answer.

This timing decision is particularly challenging because spoken interaction has no explicit turn boundaries. A silence may indicate that the user has finished speaking, but it may also correspond to a hesitation. Therefore, responding too early can interrupt the user and responding too late increases latency and makes the interaction feel unnatural. End-of-turn (EOT) detection must therefore balance responsiveness against the risk of false cutoffs.

Early approaches were mainly based on acoustic cues such as voice activity and silence duration and their evaluation cost was low \cite{ferrer2003prosody,raux2008optimizing}. Modern approaches are integrating higher-level information \cite{masumura2018neural,chang2019joint,chang22_interspeech,raju2023two}, necessitating a larger scale training and enabling competitive performance \cite{chang2019joint,chang22_interspeech}. However, this comparison remains difficult because prior studies rely on heterogeneous
datasets, annotation schemes, and evaluation protocols.

To address this lack, we propose to: (a) build TurnMaster\footnote{Dataset and code are shared at \url{https://huggingface.co/datasets/turnmaster/TurnMaster}.}, a reproducible, robust and configurable dataset for training and evaluating end-of-turn detection systems and (b) design and validate a training protocol that allows the model to adapt its response time to user requirements.

\section{Related work}
\subsection{End-of-turn Modeling} 
End-of-turn (EOT) detection determines whether a silence should be considered the end of speaker's turn or only an intermediate pause \cite{raju2023two}. Early systems relied on silence thresholds and acoustic or prosodic cues \cite{ferrer2003prosody,raux-eskenazi-2008-optimizing}, whereas neural approaches include lexical and dialogue context \cite{maier2017towards,masumura2018neural}. 

More recent models integrate end-of-turn prediction with streaming ASR, either by jointly predicting transcription and end-of-turn tokens \cite{chang2019joint,chang22_interspeech}, verifying candidate end-of-turn in a second pass \cite{raju2023two}, or using timing supervision \cite{durai2025improving}. Although these methods better distinguish hesitations from end-of-turn silences, they commonly require transcription and, in some cases, its alignment. On the other hand, there are also audio-only alternatives including Voice Activity Projection (VAP) \cite{ekstedt22_interspeech} and neural-codec models with label-delayed training \cite{udupa2025streaming}, but their latency-cutoff is generally controlled with a threshold of fixed training delay. 
This clear limitation motivates our work to directly condition the end-of-turn model on a dynamic response-time budget, enabling one model to adapt its latency-cutoff behavior at inference time.

\subsection{Datasets}
\label{sec:Existing_datasets}

Existing datasets for spoken dialogue research differ in terms of interaction structure, modality, scale, and annotation quality. We briefly review these resources with a focus on their suitability for task-oriented end-of-turn detection.

\textbf{Human-human conversational speech corpora} such as Fisher \citep{cieri2004fisher}, Switchboard \citep{godfrey1993switchboard}, the AMI Meeting Corpus \citep{carletta2005ami}, and the ICSI Meeting Corpus \citep{janin2003icsi} provide large amounts of speech and transcribed conversations. However, they are not primarily designed to represent human-machine interaction or task completion. Their open-ended conversational dynamics differ from those of voice assistants, where users typically produce short requests, structured constraints, and partial reformulations addressed to a system. In addition, these corpora generally lack task semantics and dialogue-state annotations that would support a controlled analysis of the relationship between intent and end-of-turn decisions.

\textbf{Text-based task-oriented dialogue datasets}, such as MultiWOZ \citep{multiwoz} and Taskmaster \citep{byrne-etal-2019-taskmaster}, provide rich semantic and dialogue-state information but do not contain speech or time-aligned annotations. They therefore cannot capture hesitation timing, pause duration, prosodic continuation, or the acoustic realization of disfluencies. 

Some spoken task-oriented datasets provide the \textbf{required modalities and annotations but remain limited in scale}. For example, \citep{Speculative_End_Turn_Detector} contains only 28 hours of original audio before augmentation and does not release the dataset or the code required for reproduction, while \citep{soltau-etal-2023-dstc} contains 38 hours of audio. Such volumes limit the training of robust data-intensive ASR or language modeling systems and the study of generalization across speakers and interaction contexts.

\textbf{More recent large-scale spoken task-oriented datasets} still present important limitations. SpokenWOZ \citep{spokenwoz_2024} does not provide clean reference transcripts, which are important for training and evaluating modern end-of-turn models often involving an ASR component. EasyTurn \citep{li2025easyturnintegratingacoustic} focuses on Mandarin, does not follow a standard user-agent dialogue structure, and relies on LLM-generated transcripts. 
TurnBench \citep{jiang2026turnbench} offers large-scale training data and standardized evaluation for end-of-turn detection, but focuses on human-human conversations rather than asymmetric, task-oriented user-agent interaction.

These characteristics limit their direct applicability to English voice-assistant research and controlled studies of user-agent turn-taking.
Overall, existing resources provide complementary coverage of conversational speech, task-oriented semantics, and temporal information, but do not consistently combine these properties within a single English task-oriented corpus.

\section{Building TurnMaster}
As existing datasets do not simultaneously provide the scale, task-oriented interaction structure, clean transcripts, and temporal variability required for English spoken end-of-turn research, we design TurnMaster to fill this gap by combining these properties within a unified user-agent dialogue resource. This section describes how the dataset is built.
\begin{figure}[t]
    \centering
    \resizebox{\textwidth}{!}{\begin{tikzpicture}[
  font=\sffamily,
  >={Latex[length=2.1mm,width=1.5mm]},
  input/.style={draw=border,rounded corners=2.3mm,line width=.75pt,
                minimum width=39mm,minimum height=20mm,inner xsep=1mm,inner ysep=1mm,align=center},
  stage/.style={draw=border,rounded corners=2.7mm,line width=.8pt,
                minimum height=43mm,inner xsep=1mm,inner ysep=1mm,align=center},
  heading/.style={font=\sffamily\bfseries\small,text=navy,align=center},
  detail/.style={font=\sffamily\scriptsize,text=slate,align=center},
  tinylabel/.style={font=\sffamily\tiny,text=slate,align=center},
  flow/.style={->,draw=navy!75,line width=.85pt,rounded corners=2pt},
  variantflow/.style={->,draw=purple!70,dashed,line width=.7pt,rounded corners=2pt},
  mini/.style={draw=border,fill=white,rounded corners=1.7mm,line width=.65pt,
               minimum height=23mm,align=center},
  variant/.style={draw=purple!28,fill=white,rounded corners=1.7mm,line width=.7pt,
                  minimum width=39mm,minimum height=15mm,align=center},
  icon/.style={draw=navy,line width=.7pt,rounded corners=.4mm},
]

% Two explicit inputs ------------------------------------------------------
\node[input,fill=bluebg] (task) at (0,11.5mm) {};
\draw[icon,fill=white] ($(task.center)+(-13mm,-3mm)$) rectangle ++(7mm,8mm);
\draw[icon,fill=blue!12] ($(task.center)+(-14.5mm,-1.5mm)$) rectangle ++(7mm,8mm);
\draw[blue,line width=.6pt] ($(task.center)+(-12.5mm,4mm)$) -- ++(3.5mm,0);
\draw[blue,line width=.6pt] ($(task.center)+(-12.5mm,2mm)$) -- ++(4.5mm,0);
\node[heading,anchor=west] at ($(task.center)+(-5mm,1.5mm)$) {Taskmaster 1-4};
\node[detail,anchor=west] at ($(task.center)+(-3mm,-3.5mm)$) {user transcripts};

\node[input,fill=purplebg] (libri) at (0,-11.5mm) {};
% speaker bust and reference waveform
\draw[icon,fill=white] ($(libri.center)+(-13mm,2.2mm)$) circle (2.7mm);
\draw[icon,fill=white] ($(libri.center)+(-17mm,-6mm)$) arc (180:0:4mm and 4mm);
\draw[purple,line width=.85pt]
  ($(libri.center)+(-9mm,0)$) -- ++(2mm,0) -- ++(1mm,2.5mm) --
  ++(1.5mm,-5mm) -- ++(1.4mm,4mm) -- ++(2mm,-1.5mm) -- ++(2mm,0);
\node[heading,anchor=west] at ($(libri.center)+(-0.5mm,1.5mm)$) {LibriSpeech};
\node[detail,anchor=west] at ($(libri.center)+(-0.5mm,-2.5mm)$) {reference voices};

% Qwen synthesis stage -----------------------------------------------------
\node[stage,fill=tealbg,minimum width=38mm] (tts) at (57mm,0) {};
% microphone and waveform pictogram
\draw[icon,fill=white] ($(tts.center)+(-12mm,5mm)$) rectangle ++(5mm,8mm);
\draw[navy,line width=.7pt] ($(tts.center)+(-13.5mm,8mm)$) arc (180:360:4mm and 5mm);
\draw[navy,line width=.7pt] ($(tts.center)+(-9.5mm,3mm)$) -- ++(0,-2mm);
\draw[navy,line width=.7pt] ($(tts.center)+(-12mm,1mm)$) -- ++(5mm,0);
\draw[teal,line width=1pt]
  ($(tts.center)+(-3mm,8mm)$) -- ++(2mm,0) -- ++(1.4mm,3mm) --
  ++(2.2mm,-7mm) -- ++(2mm,5mm) -- ++(1.8mm,-2mm) -- ++(2.7mm,0);
\node[heading,anchor=north] at ($(tts.center)+(0,-1mm)$) {Qwen3-TTS};
\node[detail,anchor=north] at ($(tts.center)+(0,-6mm)$) {voice cloning};

% Both inputs feed Qwen3-TTS directly.
\draw[flow] (task.east) -- ++(7mm,0) |- ($(tts.west)+(0,6mm)$);
\draw[flow] (libri.east) -- ++(7mm,0) |- ($(tts.west)+(0,-6mm)$);
\node[tinylabel,anchor=south] at ($(task.east)+(9mm,-3mm)$) {text};
\node[tinylabel,anchor=north] at ($(libri.east)+(10mm,3mm)$) {voice};

% Explicit quality checks --------------------------------------------------
\node[stage,fill=orangebg,minimum width=66mm] (quality) at (118mm,0) {};
\node[heading,anchor=north] at ($(quality.north)+(0,-3mm)$) {Quality checks};

\node[mini,minimum width=29mm] (asr) at ($(quality.center)+(-16mm,-3mm)$) {};
\node[circle,draw=orange,fill=orangebg,text=orange,font=\bfseries\tiny,
      minimum size=5.7mm,inner sep=0pt] at ($(asr.center)+(-5mm,6mm)$) {Whisper};
\node[circle,draw=orange,fill=orangebg,text=orange,font=\bfseries\tiny,
      minimum size=5.7mm,inner sep=0pt] at ($(asr.center)+(5mm,6mm)$) {Parakeet};
\node[font=\sffamily\bfseries\scriptsize,text=navy] at ($(asr.center)+(0,0)$) {Dual ASR};
\node[tinylabel,text=red] at ($(asr.center)+(0,-5mm)$) {reject if both WER $>.2$};

\node[mini,minimum width=27mm] (duration) at ($(quality.center)+(16mm,-3mm)$) {};
% clock icon
\draw[orange,line width=.8pt,fill=orangebg] ($(duration.center)+(0,6mm)$) circle (3.4mm);
\draw[orange,line width=.8pt] ($(duration.center)+(0,6mm)$) -- ++(0,2.2mm);
\draw[orange,line width=.8pt] ($(duration.center)+(0,6mm)$) -- ++(1.8mm,-1.2mm);
\node[font=\sffamily\bfseries\scriptsize,text=navy] at ($(duration.center)+(0,0)$) {Duration};
\node[tinylabel,text=orange] at ($(duration.center)+(0,-5mm)$) {keep 1-18 s};
\node[tinylabel,text=red] at ($(duration.center)+(0,-7mm)$){exclude outliers};

\draw[flow] (tts.east) -- (quality.west);

% Released dataset ---------------------------------------------------------
\node[stage,fill=greenbg,minimum width=38mm] (data) at (180mm,0) {};
\draw[icon,fill=white] ($(data.center)+(-7mm,3mm)$) arc (180:360:7mm and 2.4mm)
  -- ++(0,8mm) arc (0:-180:7mm and 2.4mm) -- cycle;
\draw[navy,line width=.7pt] ($(data.center)+(-7mm,11mm)$) arc (180:540:7mm and 2.4mm);
\draw[green,line width=1pt] ($(data.center)+(-3.5mm,7mm)$) -- ++(7mm,0);
\draw[green,line width=1pt] ($(data.center)+(-3.5mm,4.5mm)$) -- ++(7mm,0);
\node[heading,anchor=north] at ($(data.center)+(0,-1mm)$) {TurnMaster};
\node[detail,anchor=north] at ($(data.center)+(0,-6mm)$) {audio + text + metadata};
\draw[flow] (quality.east) -- (data.west);

% Evaluation variants -----------------------------------------------------
\node[variant] (hesitation) at (57mm,-37mm) {};
% speech bubble
\draw[purple,line width=.7pt,fill=purplebg,rounded corners=1mm]
  ($(hesitation.center)+(-15mm,-1mm)$) rectangle ++(10mm,8mm);
\draw[purple,line width=.7pt,fill=purplebg]
  ($(hesitation.center)+(-10mm,-1mm)$) -- ++(2mm,-3mm) -- ++(1mm,3mm);
\node[font=\sffamily\bfseries\tiny,text=purple] at ($(hesitation.center)+(-10mm,3mm)$) {uh};
\node[font=\sffamily\bfseries\scriptsize,text=navy,anchor=west]
  at ($(hesitation.center)+(-2mm,2mm)$) {Hesitation};
\node[tinylabel,anchor=west] at ($(hesitation.center)+(-2mm,-3mm)$) {insert uh / hmm};

\node[variant,minimum width=50mm] (pause) at (108mm,-37mm) {};
% waveform with an emphasized gap
\draw[teal,line width=.9pt]
  ($(pause.center)+(-23mm,2mm)$) -- ++(3mm,0) -- ++(1.5mm,3mm) -- ++(2mm,-6mm) -- ++(2mm,5mm);
\draw[teal,line width=.9pt]
  ($(pause.center)+(-10mm,2mm)$) -- ++(2mm,-3mm) -- ++(2mm,5mm) -- ++(3mm,0);
\draw[teal,densely dotted,line width=.8pt] ($(pause.center)+(-14mm,-5mm)$) -- ($(pause.center)+(-10mm,-5mm)$);
\node[font=\sffamily\bfseries\scriptsize,text=navy,anchor=west]
  at ($(pause.center)+(-1mm,2mm)$) {Pause duration};
\node[tinylabel,anchor=west] at ($(pause.center)+(-1mm,-3mm)$) {extend silence 0.1-2 s};

\node[draw=purple!30,rounded corners=2.5mm,line width=.65pt,
      fit=(hesitation)(pause),inner xsep=4mm,inner ysep=5mm] (variantbox) {};
\node[fill=white,font=\sffamily\bfseries\tiny,text=purple,inner xsep=2mm]
  at (variantbox.north) {EVALUATION VARIANTS};

% Dashed arrows show the exact insertion points.
\draw[variantflow] (hesitation.north) -- ++(0,7mm) -| ($(task.east)+(5mm,0)$);
\draw[variantflow,draw=teal!75] (pause.north) -- ++(0,7mm) -| ($(tts.east)!0.5!(quality.west)$);

% \node[font=\sffamily\bfseries\tiny,text=slate,anchor=south west]
%   at ($(task.north west)+(0,6mm)$) {TURNMASTER DATA CONSTRUCTION};

\end{tikzpicture}}
    \caption{Illustration of TurnMaster construction pipeline.}
    \label{fig:pipeline_overview}
\end{figure}
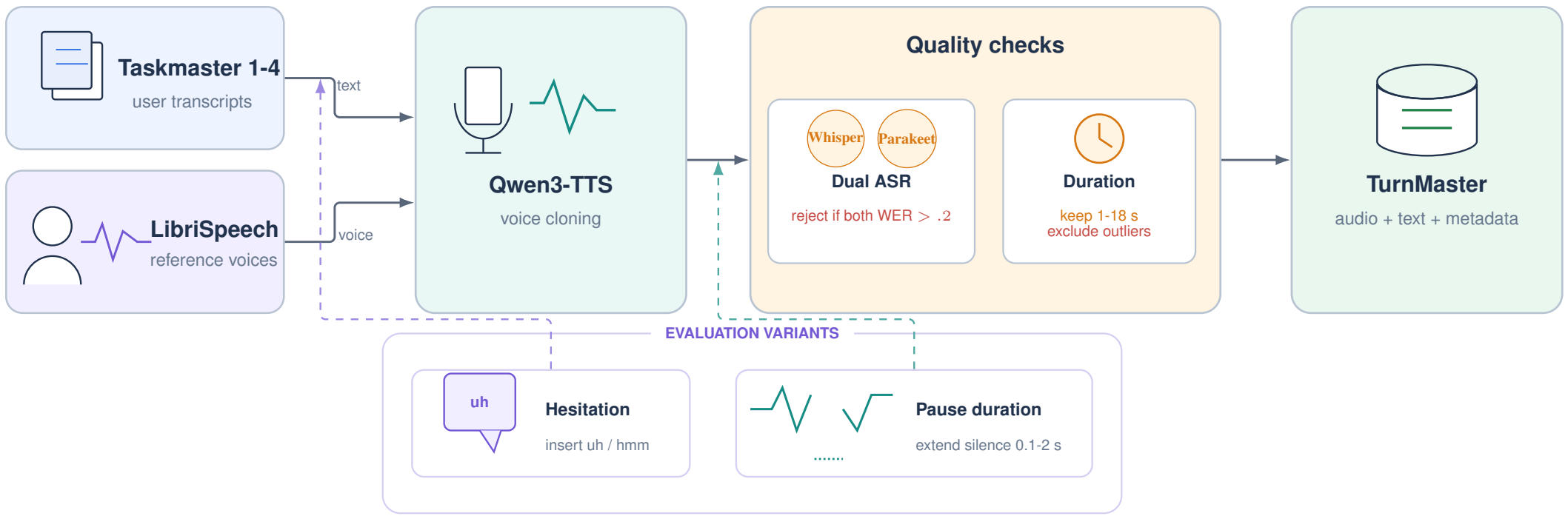
\paragraph{Generation}
TurnMaster is constructed by synthesizing the user turns extracted from dialogues of the four versions of the Taskmaster dataset \cite{byrne-etal-2019-taskmaster}. Taskmaster-1 and Taskmaster-2 contain realistic spoken and written task-oriented dialogues across domains such as restaurants, travel, entertainment, and services, while Taskmaster-3 focuses on movie-ticket booking and Taskmaster-4 provides coffee-ordering dialogues.

The pipeline, illustrated in \autoref{fig:pipeline_overview}, aims to preserve the correspondence between transcripts and audio while providing speaker diversity and preventing speaker overlap across dataset splits.

We use Qwen3-TTS~\cite{hu2026qwen3ttstechnicalreport} for speech synthesis and voice cloning, with reference speakers selected from LibriSpeech \cite{7178964}. Assistant turns are not synthesized, since the benchmark focuses on detecting the end of the user turn. In a voicebot, the assistant response is generated from text that is already available internally; consequently, ASR is only required for the user speech. Thus, synthesizing assistant turns would add complexity without directly contributing to the target task.

To prevent speaker leakage, we assign LibriSpeech speakers to the synthetic splits according to the original LibriSpeech partition: training speakers are used only for training, development speakers only for development, and test speakers only for testing. Within each split, a single cloned voice is assigned to each Taskmaster dialogue, and all user turns from that dialogue are synthesized with the same voice. This preserves dialogue-level speaker consistency while avoiding unrealistic speaker changes between turns.

\paragraph{Curation}
Synthetic speech is not always a faithful realization of its input transcript. TTS systems may introduce omissions, repetitions, pronunciation errors, or other artifacts. Since our benchmark targets controlled end-of-turn evaluation, we curate the generated corpus to ensure sufficient consistency between speech and text. The curation combines dual-ASR validation with duration-based heuristics.

Each utterance is transcribed independently by Whisper-large-v3 \citep{radford2022robustspeechrecognitionlargescale} and Parakeet-CTC-1.1B \citep{2023arXiv230505084R}. The WER is computed between each hypothesis and the original Taskmaster transcript after normalization with the Whisper normalizer. These ASR systems provide complementary validation signals because they rely on different architectures and decoding mechanisms. An utterance is discarded only when its WER exceeds the threshold for both systems, reducing the risk of removing valid samples because of an error specific to a single recognizer.

We set the WER threshold to $0.2$. Approximately $80\%$ of the utterances fall below this threshold for each ASR system individually. We also remove utterances shorter than one second or longer than 18 seconds. Even if real short utterances may also play a substantial role in turn-taking context~\cite{heldner2011very}, we remove very short ones because we observe that they were more prone to hallucinations during the synthesis. Unusually long utterances may indicate abnormal generations near the synthesis duration limit. 

More details on the filtering process are provided in Appendix \ref{app:filtering_results}

\begin{table}[ht]
    \centering
    \caption{Dataset statistics}
    \label{tab:dataset_statistics}
    \resizebox{0.9\linewidth}{!}{
    \begin{tabular}{lccc}
        \toprule
        TurnMaster variants & Duration (h) & \# Samples & Mean Sample Duration (s) \\
        \midrule
        Raw
            & 399 & 549107 & 2.6159 \\
        Filtered
            & 305 & 374691 & 2.9334 \\
        Filtered + silence
            & 522 & 374691 & 5.0181 \\
        Disfluences raw
            & 508 & 549107 & 3.3332 \\
        Disfluences filtered
            & 311 & 300370 & 3.727 \\
        Disfluences filtered + silence
            & 430 & 300370 & 5.1610 \\
        \bottomrule
    \end{tabular}}
\end{table}

Before curation, the benchmark contains approximately 500,000 utterances, corresponding to 400 hours of speech, with an average duration of 2.6 seconds, as shown in Table \ref{tab:dataset_statistics}. 

\paragraph{Evaluation variants}

To enable more complete evaluation of end-of-turn robustness, we derive three variants from the curated corpus:

$Silence$ variant is synthesized from the original Taskmaster transcripts with additional within-turn silence to model intermediate pauses. Silence regions are detected in the synthesized audio using energy-based VAD \citep{vad_Zhang}, after which a subset is sampled uniformly and extended by inserting zero-valued frames. 
The added duration is sampled either uniformly or from an exponentially decaying distribution, with duration from 0.1 to 2 seconds. 
This approach offers a simple and effective means of generating temporally challenging examples for end-of-turn decisions. Note that the resulting pauses do not capture every acoustic detail of natural hesitation, such as breathing, microphone noise, or room-tone variations. Nevertheless, they provide a useful controlled baseline and a foundation for developing more acoustically realistic dataset variants.

$Disfluences$ variants inserts simple fillers, such as *uh* or *hmm*, into the transcripts before speech synthesis. Insertion points are sampled uniformly, except for the final position, based on the assumption that speakers do not hesitate once their turn is complete. 
This lightweight and controllable strategy provides a practical way to systematically study the impact of lexical disfluencies, while also leaving room for future variants that better model their natural distribution \citep{shriberg2001ecology}.

$Silence+Disfluences$ combines disfluencies and silence insertions described above.

\begin{figure}[b]
    \centering
    \includegraphics[width=0.9\textwidth]{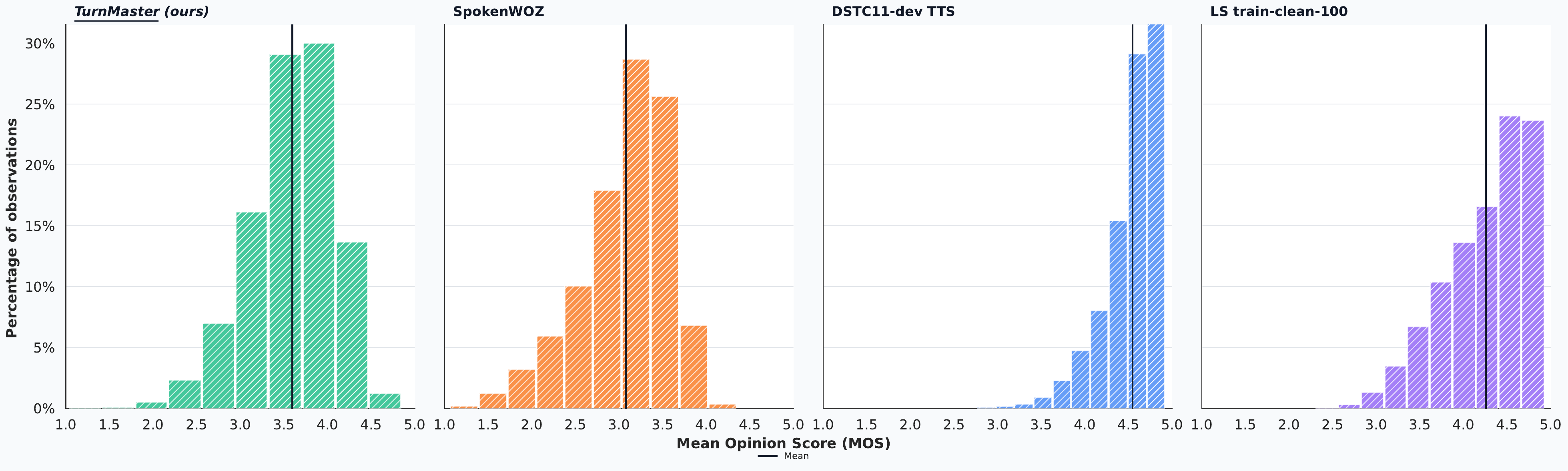}
    \caption{Illustration of the Mean Opinion Score (MOS) distribution of our dataset compared to the other datasets.}
    \label{fig:mos_analysis}
\end{figure}
\paragraph{Analysis}
After building the dataset, we also analyze its quality by inspecting two complementary dimensions: speaker separation across dataset splits and perceptual audio quality. 
We first verify whether speaker identities are effectively separated across splits, despite the use of different voices during data generation.
To this end, we use the SpeechBrain implementation of the ECAPA-TDNN \cite{Desplanques_2020} to extract speaker embeddings from the generated audio files (Appendix \ref{Speaker_verification_methodology}).
The average positive and negative cosine similarities are stable across split pairs and well separated (positives $\approx 0.68$, negatives $\approx 0.15$).
The Equal Error Rate (EER) remained stable at approximately 3\%. 
Although this is higher than the sub-1\% EER commonly reported for ECAPA-TDNN on matched VoxCeleb-style benchmarks, it is consistent with the results reported under cross-domain and mismatch conditions. 
For example, \cite{sztaho2023language} obtained a 3.1\% EER when applying a VoxCeleb-trained ECAPA-TDNN to Hungarian forensic speech, with cross-task comparisons reaching 3.6\%. Overall, these results suggest limited cross-split speaker confusion and reasonably stable within-speaker representations.

We then assess perceptual audio quality to determine whether synthetic speech is comparable to human task-oriented speech datasets.
We estimate the Mean Opinion Score using the WhisQA model \cite{close2025whisqa} and compare TurnMaster's score distribution with those of other datasets. As shown in Figure \ref{fig:mos_analysis}, TurnMaster's distribution is closer to that of SpokenWOZ. By contrast, DSTC11-dev TTS, which also contains synthetic speech, is closer to clean LibriSpeech speech and may therefore be less representative of real conversational conditions.

\section{Designing an end-of-turn detection system}
\label{subsec:EOT_loss}

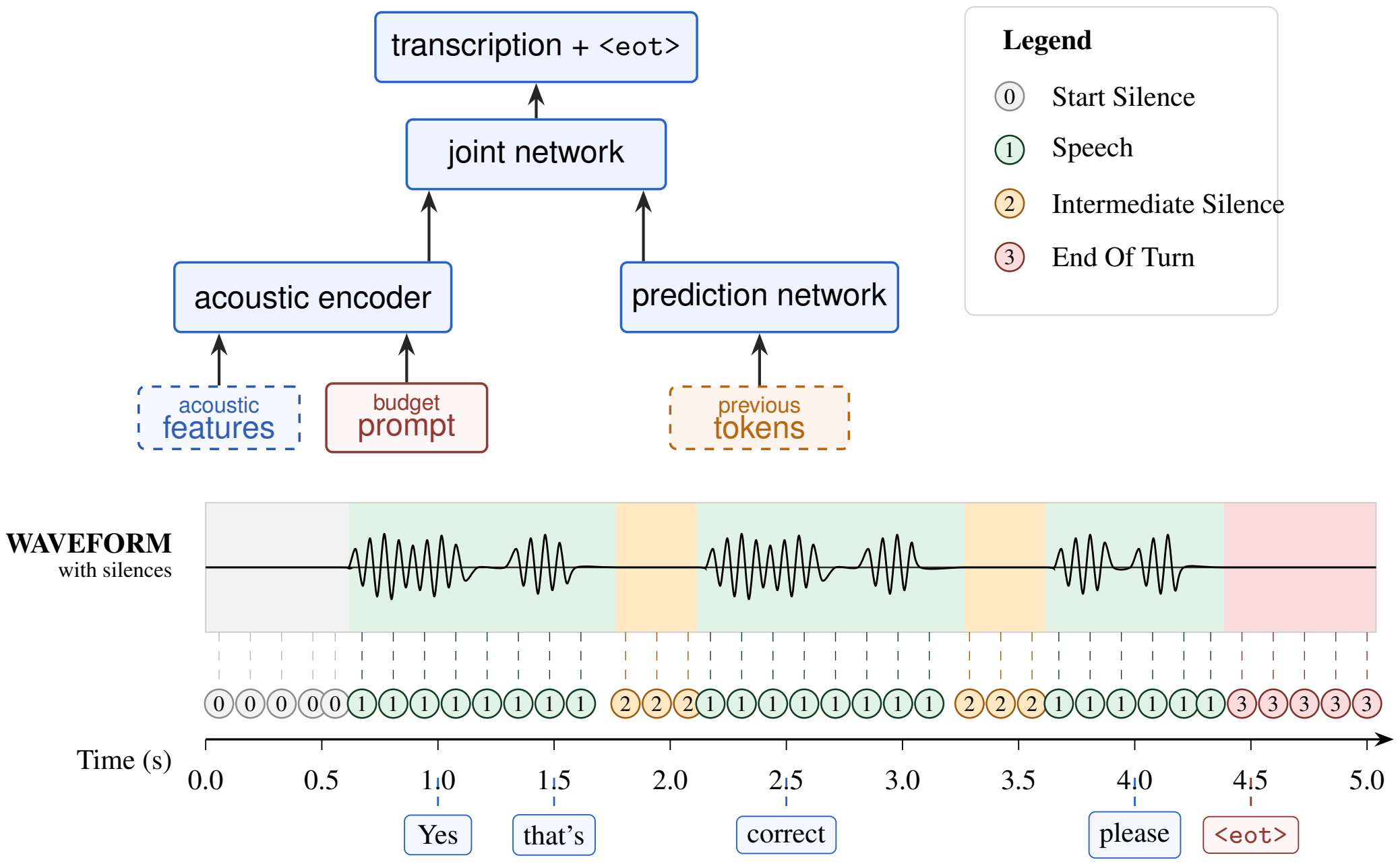
\begin{figure}[ht]
      \centering
      \resizebox{\linewidth}{!}{
          \begin{tikzpicture}[x=1cm,y=1cm,font=\sffamily,>=Stealth]

% ------------------------------------------------
% Couleurs
% ------------------------------------------------
\definecolor{modelblue}{RGB}{35,100,210}
\definecolor{modelbluefill}{RGB}{237,244,255}
\definecolor{speechgreen}{RGB}{225,242,230}
\definecolor{silenceorange}{RGB}{255,232,195}
\definecolor{eotred}{RGB}{250,220,220}

% ------------------------------------------------
% Styles
% ------------------------------------------------
\tikzset{
  modelblock/.style={
    draw=modelblue,
    fill=modelbluefill,
    rounded corners=2pt,
    line width=0.75pt,
    align=center,
    minimum height=0.78cm
  },
  flowarrow/.style={
    ->,
    draw=black!85,
    line width=0.9pt
  },
  statecircle/.style={
    circle,
    minimum size=0.32cm,
    inner sep=0pt,
    line width=0.55pt,
    font=\scriptsize
  }
}

% ------------------------------------------------
% Architecture du modèle
% ------------------------------------------------

% ------------------------------------------------
% Architecture du modèle
% ------------------------------------------------

% Blocs centraux
\node[modelblock,minimum width=3.6cm] (output) at (5.2,5.0)
  {transcription + \texttt{<eot>}};

\node[modelblock,minimum width=2.9cm] (joint) at (5.2,3.8)
  {joint network};

% Blocs décalés légèrement vers le centre :
% cela permet d'avoir des connexions verticales
% qui ne passent pas par les coins.
\node[modelblock,minimum width=3.1cm] (acoustic) at (2.7,2.2)
  {acoustic encoder};

\node[modelblock,minimum width=3.1cm] (prediction) at (7.7,2.2)
  {prediction network};

% Entrées, positionnées sous leurs points de connexion

% Entrées : léger espacement entre features et budget
\node[
  draw=blue!75!black,
  fill=blue!5,
  dashed,
  rounded corners=2pt,
  line width=0.75pt,
  align=center,
  minimum width=1.8cm,
  minimum height=0.65cm,
  text=blue!80!black
] (features) at (1.65,0.85) {
  \scriptsize acoustic\\[-1mm]features
};

\node[
  draw=red!75!black,
  fill=red!5,
  rounded corners=2pt,
  line width=0.75pt,
  align=center,
  minimum width=1.8cm,
  minimum height=0.65cm,
  text=red!75!black
] (budget) at (3.75,0.85) {
  \scriptsize budget\\[-1mm]prompt
};

\draw[flowarrow]
  (features.north) --
  ([xshift=-10.5mm]acoustic.south);

\draw[flowarrow]
  (budget.north) --
  ([xshift=10.5mm]acoustic.south);

\node[
  draw=orange!85!black,
  fill=orange!8,
  dashed,
  rounded corners=2pt,
  line width=0.75pt,
  align=center,
  minimum width=2.0cm,
  minimum height=0.65cm,
  text=orange!85!black
] (tokens) at (7.7,0.85) {
  \scriptsize previous\\[-1mm]tokens
};

\draw[flowarrow]
  (tokens.north) --
  (prediction.south);

% Réseaux vers le joint network
\draw[flowarrow]
  ([xshift=13mm]acoustic.north) --
  ([xshift=-12mm]joint.south);

\draw[flowarrow]
  ([xshift=-13mm]prediction.north) --
  ([xshift=12mm]joint.south);

% Sortie du joint network
\draw[flowarrow]
  (joint.north) --
  (output.south);

% ------------------------------------------------
% Légende
% ------------------------------------------------
\draw[draw=black!15,line width=0.5pt,rounded corners=3pt]
  (10.0,2.0) rectangle (13.5,5.45);

\node[anchor=west,font=\bfseries\small] at (10.3,5.05) {Legend};

\node[statecircle,draw=black!45,fill=gray!10] at (10.5,4.45) {0};
\node[anchor=west,font=\small] at (10.85,4.45) {Start Silence};

\node[statecircle,draw=green!45!black,fill=speechgreen] at (10.5,3.85) {1};
\node[anchor=west,font=\small] at (10.85,3.85) {Speech};

\node[statecircle,draw=orange!75!black,fill=silenceorange] at (10.5,3.25) {2};
\node[anchor=west,font=\small] at (10.85,3.25) {Intermediate Silence};

\node[statecircle,draw=red!65!black,fill=eotred] at (10.5,2.65) {3};
\node[anchor=west,font=\small] at (10.85,2.65) {End Of Turn};

% ------------------------------------------------
% Waveform
% ------------------------------------------------
\node[anchor=east,align=right,font=\small\bfseries]
  at (1.25,-0.55) {WAVEFORM};

\node[anchor=east,align=right,font=\scriptsize]
  at (1.25,-0.85) {with silences};

\fill[gray!10]        (1.5,-1.55) rectangle (3.1,-0.1);
\fill[speechgreen]    (3.1,-1.55) rectangle (6.1,-0.1);
\fill[silenceorange]  (6.1,-1.55) rectangle (7.0,-0.1);
\fill[speechgreen]    (7.0,-1.55) rectangle (10.0,-0.1);
\fill[silenceorange]  (10.0,-1.55) rectangle (10.9,-0.1);
\fill[speechgreen]    (10.9,-1.55) rectangle (12.9,-0.1);
\fill[eotred]         (12.9,-1.55) rectangle (14.6,-0.1);

\draw[draw=black!18,line width=0.45pt]
  (1.5,-1.55) rectangle (14.6,-0.1);

\draw[black!80,line width=0.55pt]
  (1.5,-0.825) -- (14.6,-0.825);

\draw[black,line width=0.6pt] plot[smooth] coordinates {
  (1.5,-0.825)(3.0,-0.825)(3.1,-0.825)
  (3.18,-0.62)(3.26,-1.03)(3.34,-0.50)(3.42,-1.15)
  (3.50,-0.45)(3.58,-1.18)(3.66,-0.52)(3.74,-1.05)
  (3.82,-0.58)(3.90,-1.08)(3.98,-0.52)(4.06,-1.15)
  (4.14,-0.47)(4.22,-1.05)(4.30,-0.57)(4.40,-0.97)
  (4.55,-0.825)(4.85,-0.825)
  (4.98,-0.62)(5.06,-1.03)(5.14,-0.50)(5.22,-1.12)
  (5.30,-0.46)(5.38,-1.08)(5.46,-0.55)(5.54,-1.00)
  (5.65,-0.825)(6.1,-0.825)(7.0,-0.825)(7.1,-0.825)
  (7.18,-0.62)(7.26,-1.03)(7.34,-0.50)(7.42,-1.15)
  (7.50,-0.45)(7.58,-1.18)(7.66,-0.52)(7.74,-1.05)
  (7.82,-0.58)(7.90,-1.08)(7.98,-0.52)(8.06,-1.15)
  (8.14,-0.47)(8.22,-1.05)(8.30,-0.57)(8.40,-0.97)
  (8.55,-0.825)(8.8,-0.825)
  (8.92,-0.62)(9.00,-1.03)(9.08,-0.50)(9.16,-1.12)
  (9.24,-0.46)(9.32,-1.08)(9.40,-0.55)(9.50,-0.825)
  (10.0,-0.825)(10.9,-0.825)(11.0,-0.825)
  (11.08,-0.62)(11.16,-1.03)(11.24,-0.50)(11.32,-1.12)
  (11.40,-0.46)(11.48,-1.08)(11.56,-0.55)(11.66,-0.825)
  (11.85,-0.825)(11.95,-0.62)(12.03,-1.03)(12.11,-0.50)
  (12.19,-1.12)(12.27,-0.46)(12.35,-1.08)(12.45,-0.825)
  (12.9,-0.825)(14.6,-0.825)
};

% ------------------------------------------------
% États temporels
% ------------------------------------------------
\foreach \x in {1.65,2.00,2.35,2.70,2.95} {
  \draw[dashed,gray!55,line width=0.3pt] (\x,-1.55) -- (\x,-2.15);
  \node[statecircle,draw=black!45,fill=gray!10] at (\x,-2.35) {0};
}

\foreach \x in {3.25,3.60,3.95,4.30,4.65,5.00,5.35,5.70} {
  \draw[dashed,green!45!black,line width=0.3pt] (\x,-1.55) -- (\x,-2.15);
  \node[statecircle,draw=green!45!black,fill=speechgreen] at (\x,-2.35) {1};
}

\foreach \x in {6.20,6.55,6.90} {
  \draw[dashed,orange!75!black,line width=0.3pt] (\x,-1.55) -- (\x,-2.15);
  \node[statecircle,draw=orange!75!black,fill=silenceorange] at (\x,-2.35) {2};
}

\foreach \x in {7.15,7.50,7.85,8.20,8.55,8.90,9.25,9.60} {
  \draw[dashed,green!45!black,line width=0.3pt] (\x,-1.55) -- (\x,-2.15);
  \node[statecircle,draw=green!45!black,fill=speechgreen] at (\x,-2.35) {1};
}

\foreach \x in {10.05,10.40,10.75} {
  \draw[dashed,orange!75!black,line width=0.3pt] (\x,-1.55) -- (\x,-2.15);
  \node[statecircle,draw=orange!75!black,fill=silenceorange] at (\x,-2.35) {2};
}

\foreach \x in {11.05,11.40,11.75,12.10,12.45,12.75} {
  \draw[dashed,green!45!black,line width=0.3pt] (\x,-1.55) -- (\x,-2.15);
  \node[statecircle,draw=green!45!black,fill=speechgreen] at (\x,-2.35) {1};
}

\foreach \x in {13.10,13.45,13.80,14.15,14.50} {
  \draw[dashed,red!65!black,line width=0.3pt] (\x,-1.55) -- (\x,-2.15);
  \node[statecircle,draw=red!65!black,fill=eotred] at (\x,-2.35) {3};
}

% ------------------------------------------------
% Axe temporel
% ------------------------------------------------
\draw[->,line width=0.7pt] (1.5,-2.75) -- (14.8,-2.75);

\node[anchor=east,font=\small] at (1.25,-3.00) {Time (s)};

\foreach \x/\t in {
  1.5/0.0,
  2.8/0.5,
  4.1/1.0,
  5.4/1.5,
  6.7/2.0,
  8.0/2.5,
  9.3/3.0,
  10.6/3.5,
  11.9/4.0,
  13.2/4.5,
  14.5/5.0
} {
  \draw (\x,-2.75) -- (\x,-2.87);
  \node[below=1mm,font=\small] at (\x,-2.87) {\t};
}

% ------------------------------------------------
% Transcription produite
% ------------------------------------------------
\draw[dashed,modelblue,line width=0.6pt] (4.1,-3.18) -- (4.1,-3.58);
\node[
  draw=modelblue,
  fill=modelblue!5,
  rounded corners=2pt,
  minimum width=0.75cm,
  minimum height=0.4cm,
  font=\small
] at (4.1,-3.82) {Yes};

\draw[dashed,modelblue,line width=0.6pt] (5.4,-3.18) -- (5.4,-3.58);
\node[
  draw=modelblue,
  fill=modelblue!5,
  rounded corners=2pt,
  minimum width=0.9cm,
  minimum height=0.4cm,
  font=\small
] at (5.4,-3.82) {that's};

\draw[dashed,modelblue,line width=0.6pt] (8.0,-3.18) -- (8.0,-3.58);
\node[
  draw=modelblue,
  fill=modelblue!5,
  rounded corners=2pt,
  minimum width=1.0cm,
  minimum height=0.4cm,
  font=\small
] at (8.0,-3.82) {correct};

\draw[dashed,modelblue,line width=0.6pt] (11.9,-3.18) -- (11.9,-3.58);
\node[
  draw=modelblue,
  fill=modelblue!5,
  rounded corners=2pt,
  minimum width=0.85cm,
  minimum height=0.4cm,
  font=\small
] at (11.9,-3.82) {please};

\draw[dashed,red!75!black,line width=0.6pt] (13.2,-3.18) -- (13.2,-3.58);
\node[
  draw=red!75!black,
  fill=red!5,
  text=red!75!black,
  rounded corners=2pt,
  minimum width=0.9cm,
  minimum height=0.4cm,
  font=\small\bfseries
] at (13.2,-3.82) {\texttt{<eot>}};

\end{tikzpicture}
      }
      \caption{Overview of the proposed End-Of-Turn detection system with controlled delay version.}
      \label{fig:system_overview}
\end{figure}

\paragraph{System Baseline}
Our baseline is a streaming Conformer-Transducer model \citep{gulati2020conformer} with dedicated end-of-turn supervision, in the
spirit of \cite{chang22_interspeech}. The architecture comprises a causal
acoustic encoder, a transducer prediction network, and a joint network. Causal
attention and causal downsampling ensure that all decisions depend only on the
current and preceding acoustic frames.

The transducer is trained to emit a dedicated end-of-turn (EOT) symbol appended
to the end of each target sequence. At inference, greedy streaming decoding is
used, and an utterance is considered complete when the EOT symbol is emitted.
The training objective is the standard RNN-T loss,
\begin{equation}
    \mathcal{L}_{\mathrm{base}}
    =
    \mathcal{L}_{\mathrm{RNNT}}.
\end{equation}

The duration of the final silence of the training utterances provides an acoustic cue to distinguish within-turn pauses from turn completions.
However, a fixed silence duration may implicitly determine the latency/accuracy trade-off: longer silences generally reduce premature cut-offs but delay EOT predictions.

\paragraph{Response-Time Aware System}
To make this trade-off controllable, we introduce a response-time-aware variant in which the duration of the final silence is sampled during training. For each utterance \(b\), a response-time budget \(r_b\), in seconds, is sampled from a predefined interval, for example,
\begin{equation}
    r_b \sim \mathcal{U}(0.5, 1.5),
\end{equation}
and the corresponding amount of trailing silence is appended to the signal.
% The scalar \(r_b\) is provided as an additional conditioning feature to the encoder representations after downsampling. The model can therefore adapt its end-of-turn behaviour to an explicitly specified maximum response delay.

% ======================= begin OZ's bafouille =======================
The scalar \(r_b\) is provided as an additional conditioning feature to the encoder representations after downsampling. An auxiliary Binary Cross-Entropy (BCE) loss between the target labels (class $3$ vs others in \autoref{fig:system_overview}'s waveform part) and the predicted EOT probabilities is then added to encourage the model not only to emit EOT early, but most importantly to deduce from \(r_b\) its eagerness to predict EOT, i.e., otherwise it may not emit EOT within the permitted emisision interval \(r_b\), due to a too prudent behavior, and would be penalized by the BCE.
The complete objective after warmup becomes
\begin{equation}
    \mathcal{L}
    =
    \mathcal{L}_{\mathrm{RNNT}}
    +
    \lambda_{}
    \mathcal{L}_{\mathrm{delay}},
\end{equation}
where \(\lambda_{}\) controls the contribution of the auxiliary timing objective. This way, delay \(r_b\) injection and BCE loss are explicitly guiding the model to adapt its promptness to predict the EOT token with respect to \(r_b\).
% ======================= end OZ's bafouille =======================

% We further introduce an auxiliary loss that encourages the EOT token to be emitted within the permitted emission interval.
%Let \(p^{\mathrm{EOT}}_{b,t}\) denote the softmax probability assigned to the EOT symbol at encoder frame \(t\) for utterance \(b\). Let \(y_{b,t} \in \{0,1\}\) indicate whether frame \(t\) lies within the target EOT interval determined by \(r_b\). 
% This response-time loss $\mathcal{L}_{\mathrm{delay}}$ is defined as the mean Binary Cross-Entropy (BCE) between the target labels and the predicted EOT probabilities.

% The complete objective after warmup is
% \begin{equation}
%     \mathcal{L}
%     =
%     \mathcal{L}_{\mathrm{RNNT}}
%     +
%     \lambda_{}
%     \mathcal{L}_{\mathrm{delay}},
% \end{equation}
% where \(\lambda_{}\) controls the contribution of the auxiliary timing objective.

This loss is a frame-level surrogate, taking as input the
probability assigned to the EOT symbol at a particular transducer state, rather
than the exact alignment-marginal probability of emitting EOT at frame \(t\).
Nevertheless, it directly shapes the temporal distribution of EOT scores. At
inference, the desired response-time budget is supplied through the same
conditioning mechanism, allowing latency to be adjusted without retraining the
model.

\section{Results}
\paragraph{Implementation details}
The acoustic encoder is a six-layer causal Conformer with model dimension
\(d_{\mathrm{model}}=256\), eight attention heads, and feed-forward dimension
\(d_{\mathrm{ffn}}=1024\). We use rotary positional multi-head attention
(RoPE MHA), GELU activations, and a dropout rate of \(0.1\). Causal masking and
causal padding ensure streaming operation.
The transducer joint network has dimension \(d_{\mathrm{joint}}=640\), and the
prediction network uses an embedding dimension of \(d_{\mathrm{dec}}=256\).
Dropout rates of \(0.2\) and \(0.1\) are applied to the prediction-network
embeddings and layers, respectively. We train a unigram tokenizer on the
Taskmaster transcripts, resulting in a vocabulary of 1,000 symbols, including
the blank and dedicated EOT symbols.
All models are trained for up to 60 epochs with 1,000 warm-up steps, a peak
learning rate of \(8 \times 10^{-4}\), weight decay of \(0.01\), and gradient
clipping with maximum norm \(5.0\). We use batches of 32 utterances and
accumulate gradients over two batches, yielding an effective batch size of 64.
An auxiliary CTC loss, weighted by \(0.3\), is applied to the encoder during
the first 30 epochs. 
The loss weight $\lambda$ is fixed to 0.5.
Training is performed in FP16 precision.
Input audio is converted to 80-dimensional log Mel-filterbank features at a
sampling rate of \(16\,\mathrm{kHz}\), using a 512-point FFT and a
\(32\,\mathrm{ms}\) analysis window.
\begin{figure}[t]
    \centering
    \begin{subfigure}{0.32\textwidth}
        \centering
        \includegraphics[width=\linewidth]{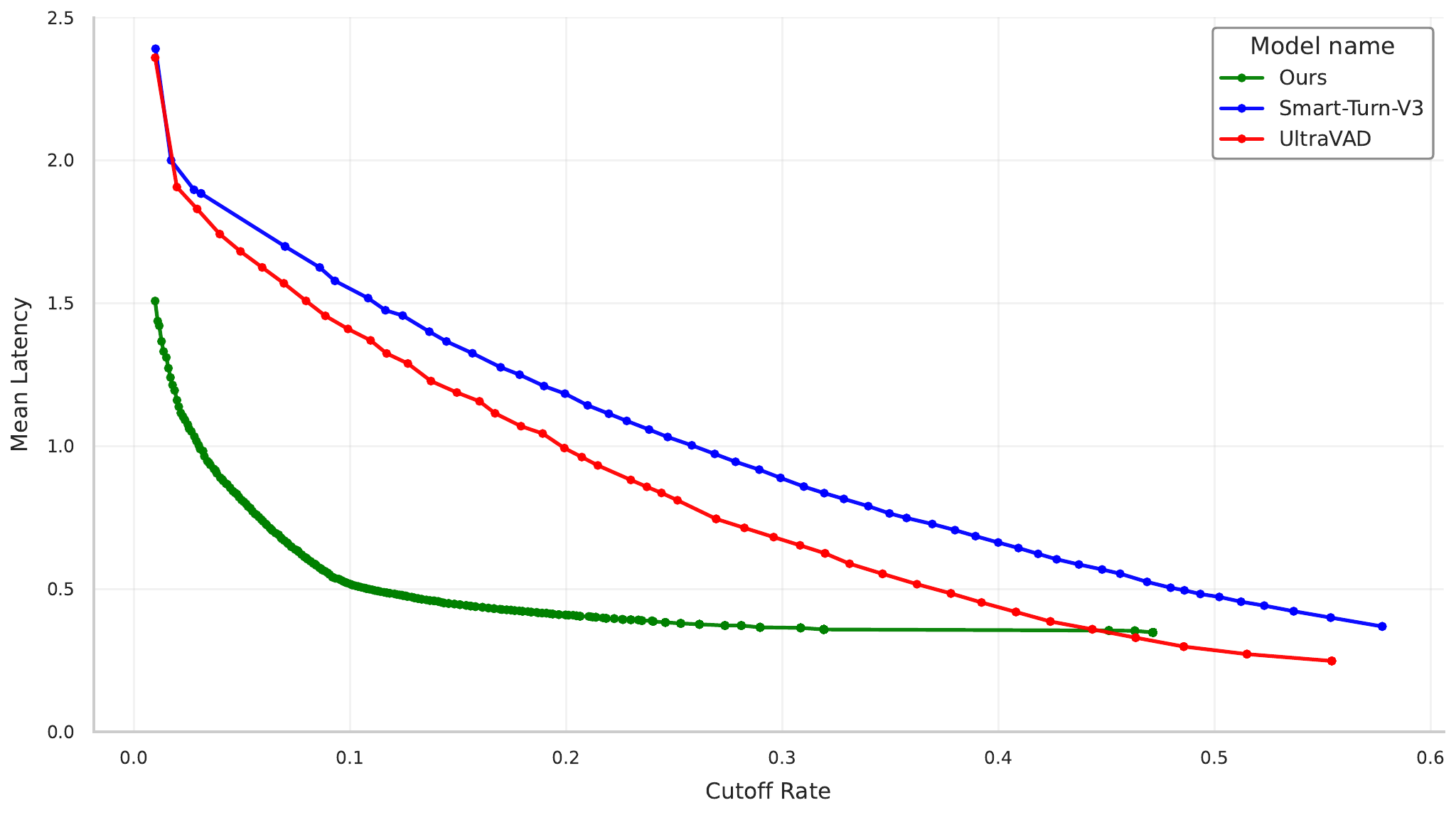}
        \caption{$Silence$ }
        \label{fig:tm_bench_base}
    \end{subfigure}
    \hfill
    \begin{subfigure}{0.32\textwidth}
        \centering
        \includegraphics[width=\linewidth]{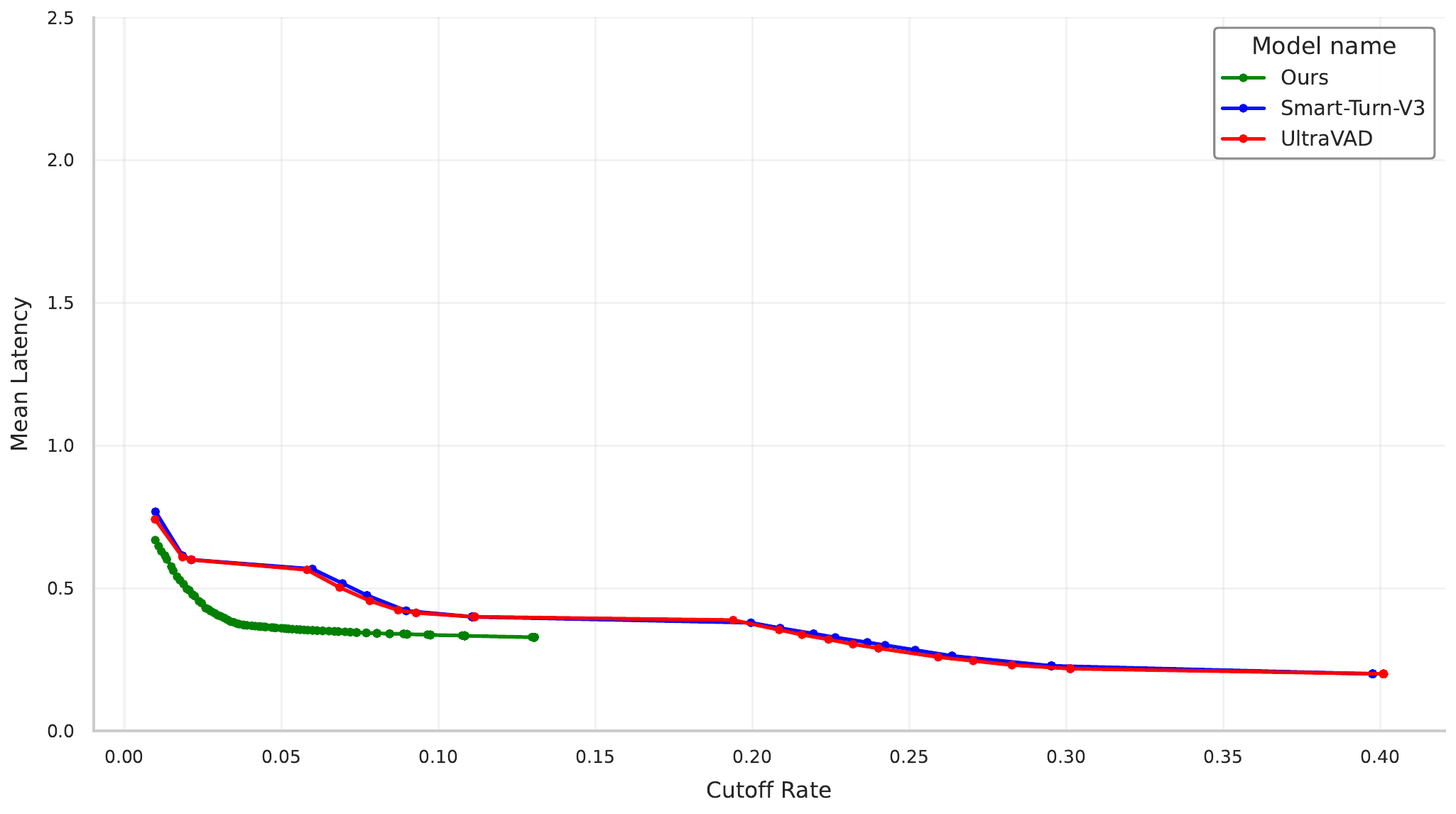}
        \caption{$Disfluences$}
        \label{fig:tm_bench_disfluences}
    \end{subfigure}
        \hfill
    \begin{subfigure}{0.32\textwidth}
        \centering
        \includegraphics[width=\linewidth]{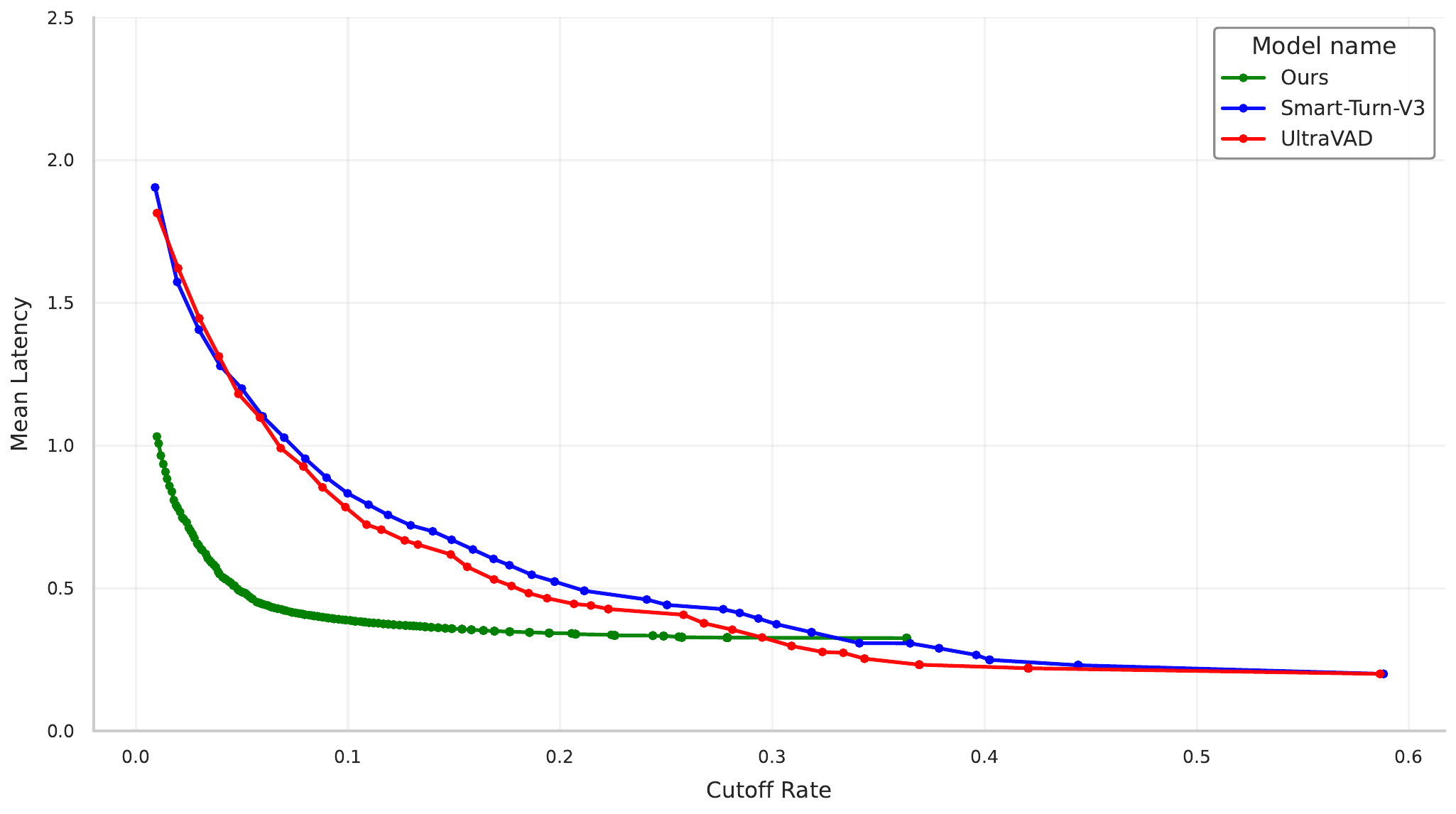}
        \caption{${Silence+Disfluences}$ }
        \label{fig:tm_bench_timedisfluences}
    \end{subfigure}
    \caption{Comparison for latency-cutoff tradeoff  between our proposed response-time aware system and two state-of-the-art methods on the different variants of TurnMaster.}
    \label{fig:bench}
\end{figure}
\paragraph{Protocol and metrics for EOT detection evaluation}

For all experiments, models are trained on TurnMaster. They are evaluated following the protocol of EOTBench (more details in appendix \ref{app:eot_bench_eval}) on both TurnMaster and EOTBench \citep{livekit_eotbench_metrics} datasets. The latter dataset is released by the company Livekit and contains 400 user turns in English in the context of user-agent conversation. It provides timestamps for silences which allows for frame wise processing. A large family of open and close sourced models have been benchmarked on it. 
This protocol especially focuses on the three following metrics.

\textit{Response-time} is the raw time at which the model emits an EOT token.
Its goal is to assess whether the response-time-aware model adapts its prediction timing to the budget supplied at inference.

\textit{Cutoff rate} is the proportion of intermediate silence spans during which the system takes the floor before the user resumes speaking. 
It measures premature interruptions and includes both model-induced and timeout-induced cutoffs.

\textit{EOT latency} is measured only on final end-of-turn silences and corresponds to the delay between the true end of user speech and the effective endpointing decision.
When no valid EOT prediction is produced before the timeout, the timeout value is assigned as latency. 

\paragraph{Benchmark with TurnMaster}

To illustrate the usefulness of TurnMaster and its variants, we evaluate two open-weight baselines alongside our best model, trained with dynamic response-time budgets, on three dataset variants.
UltraVAD\footnote{\href{https://huggingface.co/fixie-ai/ultraVAD}{https://huggingface.co/fixie-ai/ultraVAD}} is a multimodal model combining conversational text history with the audio of the current user turn. Although its training procedure and data are not publicly documented, it provides an informative comparison despite its substantially larger size. Smart-Turn-V3\footnote{\href{https://huggingface.co/pipecat-ai/smart-turn-v3}{https://huggingface.co/pipecat-ai/smart-turn-v3}} offers a closer comparison: it is fully open-source and comprises approximately 8 million parameters obtained by fine-tuning the Whisper Tiny encoder.

The resulting latency/cutoff-rate curves of $Silence$, $Disfluences$ and $Silence+Disfluences$ are shown in Figure~\ref{fig:bench}.

The results indicate that the dataset variants differ in difficulty. ${Disfluences}$  is the easiest variant, with the two models achieving comparable performance. Their performance is also similar on $Silence+Disfluences$, although the latency/cutoff-rate trade-off is less favorable. This may indicate that disfluencies provide useful cues for endpointing.

By contrast ${Silence}$ variants excludes disfluencies and intentionally removes acoustic cues associated with intermediate pauses. UltraVAD may benefit in this setting from its access to conversational context and its pretrained language-modeling capabilities. Smart-Turn-V3, which relies solely on an audio encoder, may be more affected by the absence of these cues. These differences in difficulty across variants and models suggest that TurnMaster is a promising benchmark for evaluating endpointing robustness.

\paragraph{Out of domain evaluation}
\label{EOT_BENCH_leaderboard}
\begin{figure}[tb]
    \centering
    \includegraphics[width=0.7\linewidth]{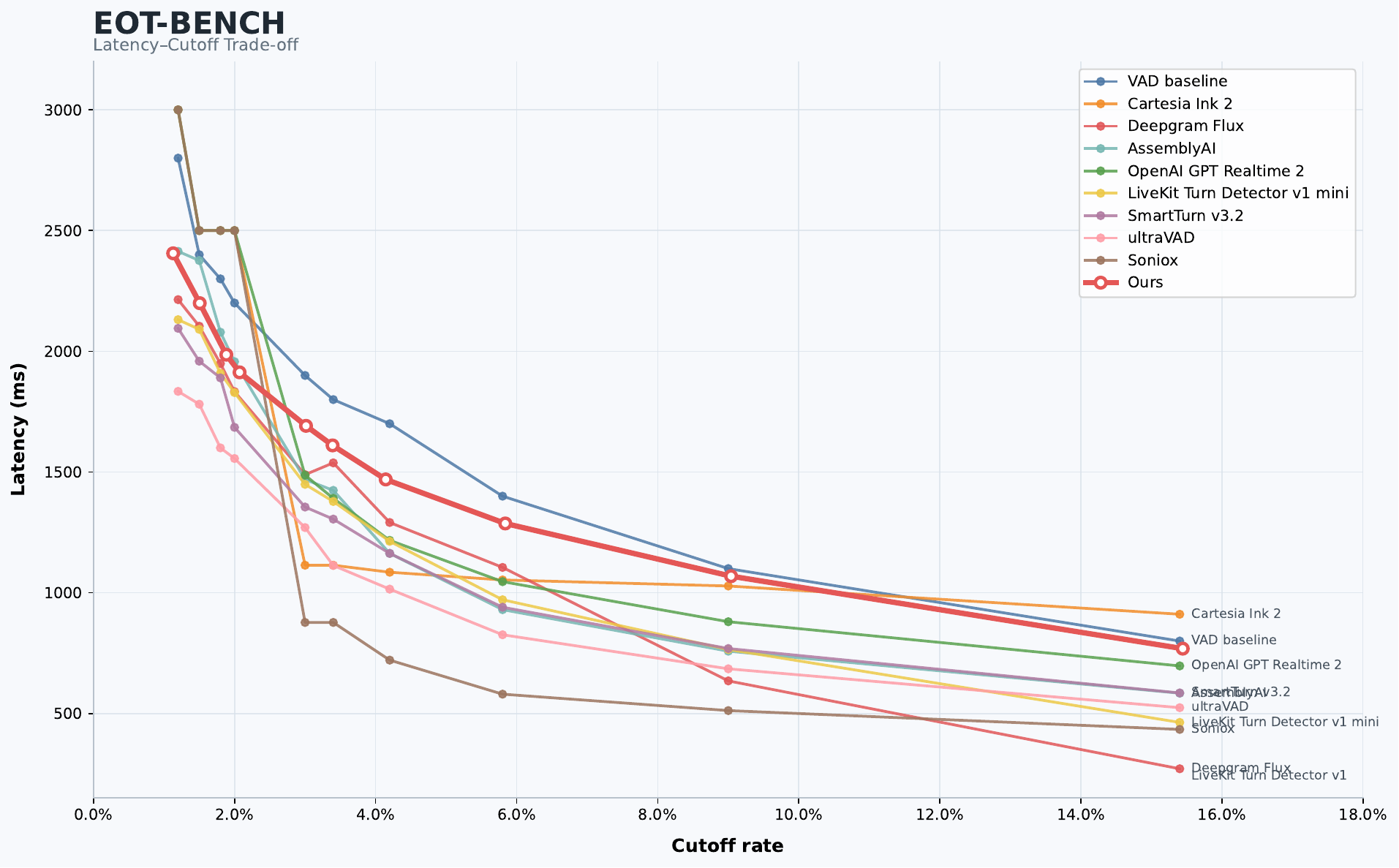}
    \caption{The EOT-bench ranking model by model for the latency-cutoff tradeoff.}
    \label{fig:eot_bench_models}
\end{figure}
Performance of the evaluated models is shown in \autoref{fig:eot_bench_models}. On this out-of-domain dataset, our system exhibits reasonable generalization performance. At cutoff rates near 1.8\%, it achieves the sixth-lowest latency among the ten models shown in the figure. Our model also performs comparably to or outperforms the energy-based VAD baseline over the range of cutoff rates evaluated. While our best model did not benefit from pretraining, it is still able to reach close to the performance of Smart-Turn-V3 at its best ranking around 1.8\% cutoff, lagging behind by 90ms.

Note that the benchmark results should be interpreted in light of the limited information available on several of the evaluated systems. Deepgram Flux, Soniox, LiveKit Turn Detector v1, AssemblyAI, Cartesia Ink 2, and OpenAI GPT Realtime 2 are proprietary or closed-source systems. For these models, information about their architecture, training data, training procedure, and learned weights is not publicly available, making a detailed like-for-like comparison with our model difficult.

The dataset also appears to contain a potentially important non-linguistic confound: click-like sounds occur near the beginning of some end silence segments. These sounds may be associated with the user disabling their microphone at the end of a turn and therefore may correlate with the endpoint timestamps. We did not intentionally fit this cue during training. Nevertheless, this dataset characteristic may explain part of the performance gap between our model and some of the strongest systems in the benchmark that may fit this bias during training. Interestingly, listening to Smart-Turn-V3 samples from its training set\footnote{\href{https://huggingface.co/datasets/pipecat-ai/smart-turn-data-v3.2-train}{https://huggingface.co/datasets/pipecat-ai/smart-turn-data-v3.2-train}} showed the presence of the same recording artifacts that may help the model perform well on this benchmark. 

Overall, the model trained on the TurnMaster variant with inserted silences and response-time-budget conditioning achieved clear generalization on the out-of-domain test set. This result suggests that our proposed dataset contains sufficient acoustic and linguistic variability to support the training of endpointing models and that the learned behaviour is not limited to the training domain. These findings provide evidence that the TurnMaster dataset is suitable for EOT detection research.

\paragraph{Supplementary analysis of our system on TurnMaster}
A central question is whether training with the auxiliary EOT-timing loss enables the model to adapt its EOT timing to the response-time budget specified at inference. We therefore analyze whether the model adjusts when it emits an EOT token as the requested budget changes, independently of whether the resulting endpoint is correct.

\begin{figure}[t]
    \centering
    \begin{subfigure}{0.45\textwidth}
        \centering
        \includegraphics[width=\linewidth]{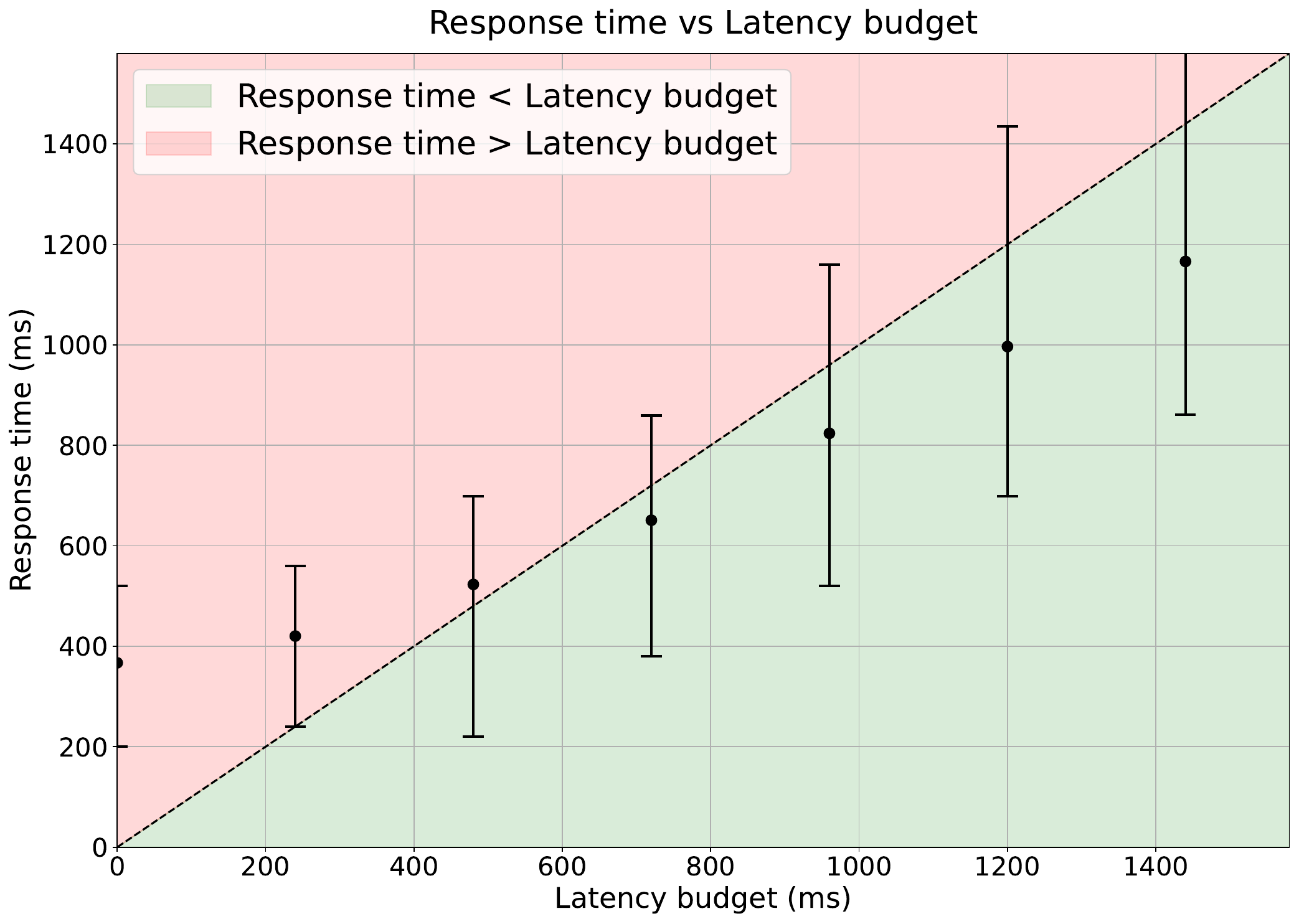}
        \caption{TurnMaster}
    \end{subfigure}
    \hfill
    \begin{subfigure}{0.45\textwidth}
        \centering
        \includegraphics[width=\linewidth]{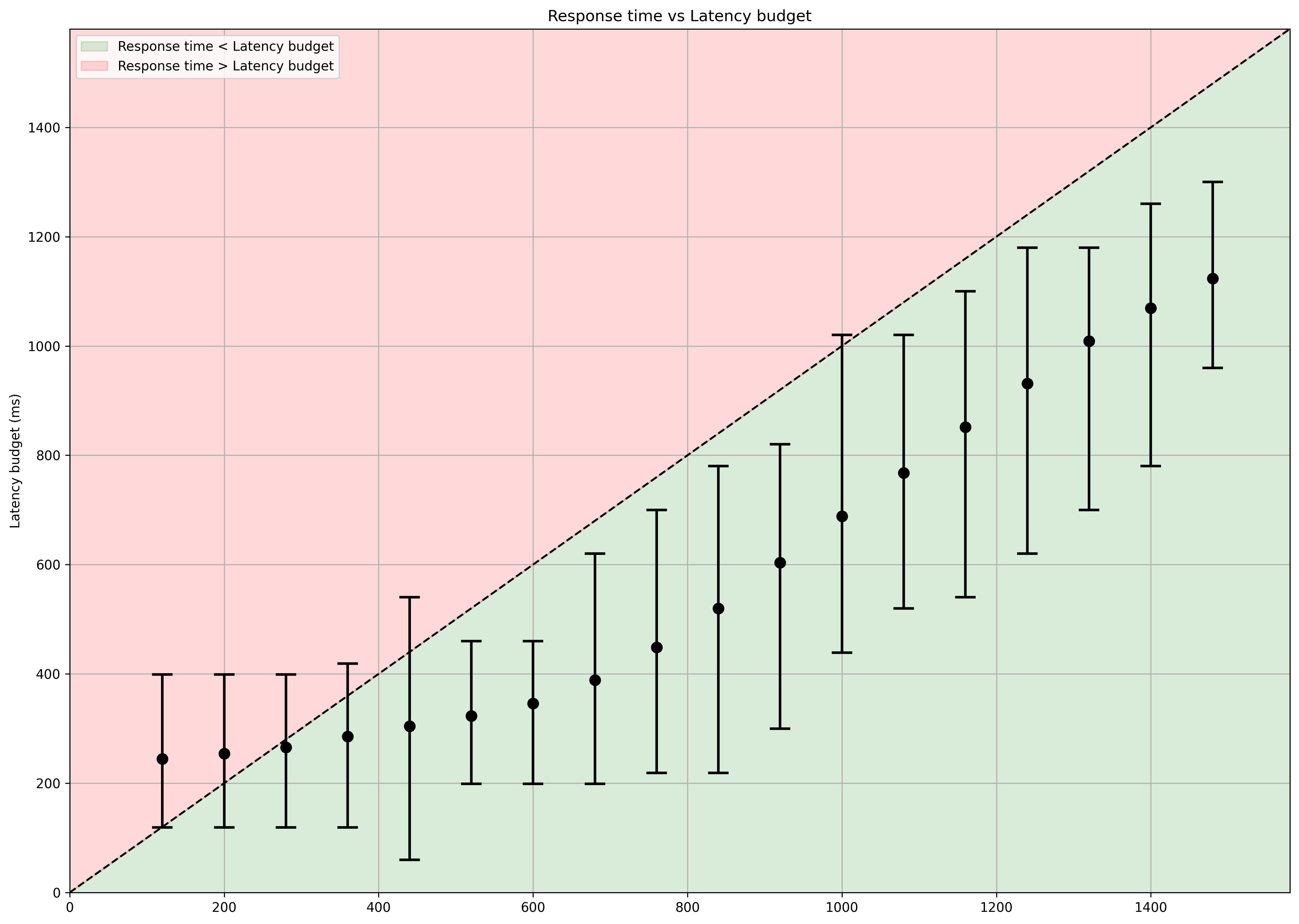}
        \caption{EOTBench}
    \end{subfigure}
\caption{Response time as a function of the prompt budget for the response-time-aware system. Red area denotes the case when the response-time budget is not respected, green area when it is.}
\label{fig:latency_budget}
\end{figure}

Figure~\ref{fig:latency_budget} shows response time as a function of the requested response-time budget for our best-performing model, trained with budgets sampled from $[500,1500]$~ms. Points indicate mean response times, while error bars denote the non-outlier range according to Tukey's rule..

Two observations indicate that the model adapts its response time to the requested budget. First, the upper end of the non-outlier response-time range stay near the requested budget in green, indicating that the model can make use of a larger available latency budget. Second, both the mean response time and its non-outlier dispersion increase as the requested budget increases. This suggests that the model does not simply adopt a fixed response time, but adjusts its EOT timing according to the specified constraint. 

\begin{figure}[t]
    \centering
    \begin{subfigure}{0.45\textwidth}
        \centering
        \includegraphics[width=\linewidth]{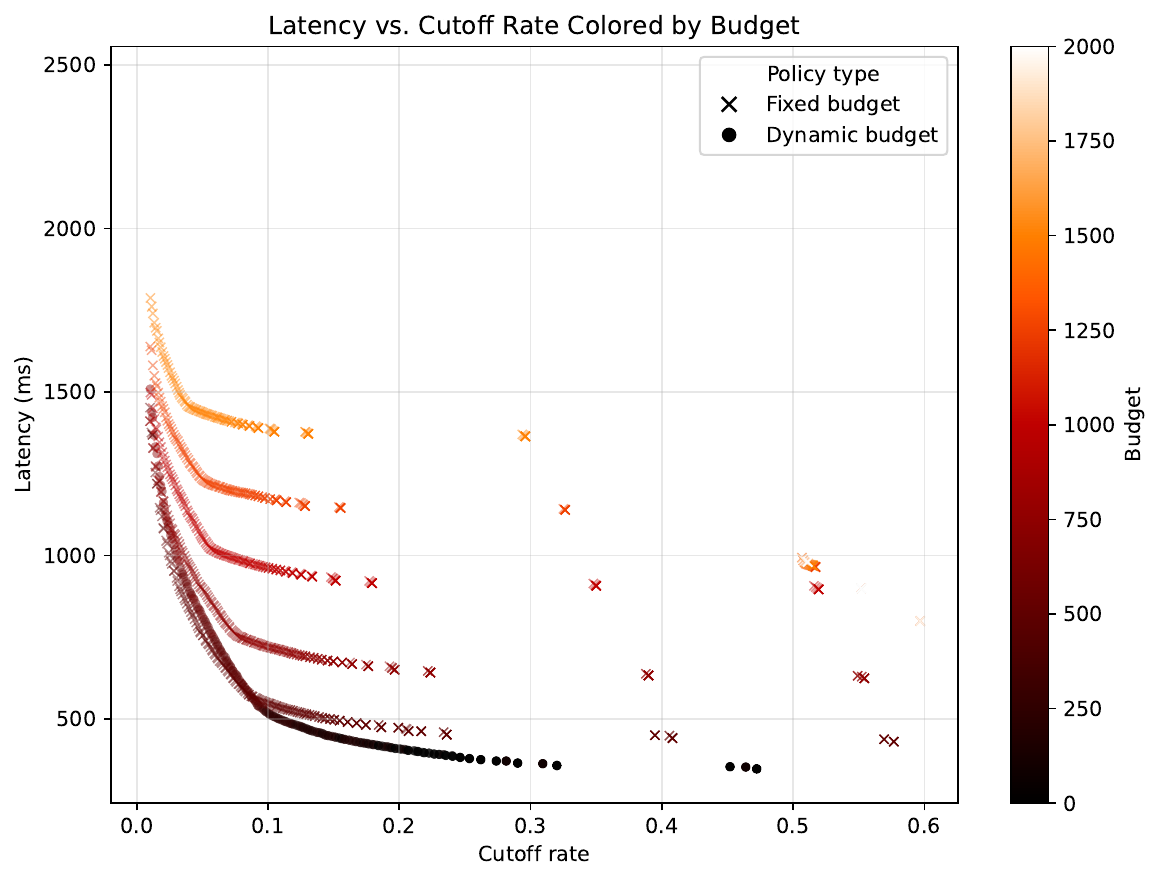}
        \caption{TurnMaster}
    \end{subfigure}
    \hfill
    \begin{subfigure}{0.45\textwidth}
        \centering
        \includegraphics[width=\linewidth]{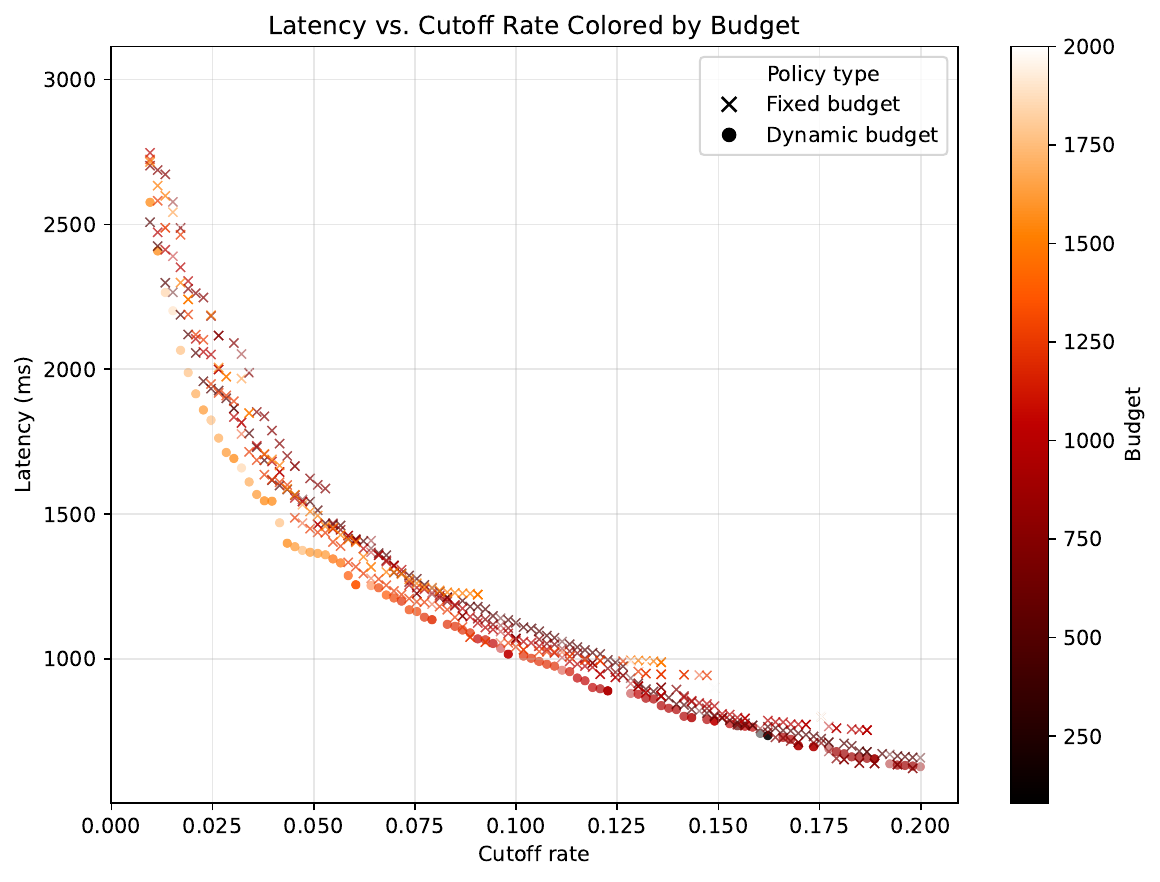}
        \caption{EOTBench}
        
    \end{subfigure}
\caption{Latency-cutoff-rate trade-off for fixed-budget and range-conditioned EOT models on TurnMaster and EOTBench. Crosses denote models trained with a single fixed response-time budget, with color indicating the fixed training budget. Circles denote a single model trained with budgets sampled from $[500,1500]$~ms, with color indicating the prompt budget specified at inference.}
\label{fig:latency_fixed_vs_range}
\end{figure}

We next investigate whether conditioning on a range of response-time budgets improves the trade-off between latency and cutoff rate. Figure~\ref{fig:latency_fixed_vs_range} compares models trained with a single fixed response-time budget against a model trained with a range of budgets.

Cross markers denote models trained with a single fixed budget of $500$, $750$, $1000$, $1250$, or $1500$~ms. Their color indicates the training budget. Circular markers denote our best-performing model, trained with budgets sampled from $[500,1500]$~ms. Their color indicates the response-time budget specified at inference. All other training hyperparameters are kept identical.
Across most of the evaluated latency range, the range-conditioned model achieves a lower cutoff rate than the fixed-budget models at comparable response latencies. Moreover, the circular markers span a range of inference-time budget color, demonstrating that a single model can be adjusted to different latency-cutoff trade-offs at inference time. In contrast, the fixed-budget models require a separately trained model for each target operating point.

Overall, these results indicate that training a single EOT model with a distribution of response-time budgets is preferable to training separate models for individual fixed budgets.

\section{Limitations}
TurnMaster relies on synthetic speech and conversations, which enable controlled, large-scale data generation but may not fully capture the acoustic, prosodic, temporal, and interactional variability of real human-machine conversations. In particular, pause distributions, disfluencies, hesitations, and turn-taking patterns may differ from those observed in real-world interactions. 
In addition, the benchmarking of the proposed variants remains incomplete, and the evaluation was conducted under emulated streaming conditions rather than within a complete real-time voicebot pipeline.

\section{Conclusions}
We introduced TurnMaster, a large-scale synthetic benchmark for both training and evaluating end-of-turn detection in English task-oriented dialogue.
The dataset combines speech, transcripts, dialogue structure, speaker variation, and controlled temporal perturbations. 
We also proposed a streaming Conformer-Transducer conditioned on a response-time budget. 
Experiments show that the model can adjust its response-time at inference time and achieve a competitive latency/cutoff trade-off.
Moreover, the proposed model trained on TurnMaster generalizes well on EOTBench, an out-of-domain test set.

Future work will extend the evaluation to the additional TurnMaster variants already generated, including LLM-augmented versions. Word-level timestamps 
%obtained with the NeMo Forced Aligner \citep{rastorgueva23_nemo_forced_aligner} 
could support more realistic pause modelling and silence insertion. Context-sensitive LLM-based disfluency generation may likewise provide more natural hesitations, repetitions, and self-repairs. Finally, further experiments could investigate pretrained initialization and evaluate the models in integrated voicebot systems. Preliminary results obtained by fine-tuning a GigaSpeech-pretrained Conformer-Transducer XL model \citep{chen2021gigaspeech} on several TurnMaster variants are promising.

\bibliography{biblio}

\begin{thebibliography}{10}

\bibitem{barrault2023seamless}
Lo{\"\i}c Barrault, Yu-An Chung, Mariano~Coria Meglioli, David Dale, Ning Dong, Mark Duppenthaler, Paul-Ambroise Duquenne, Brian Ellis, Hady Elsahar, Justin Haaheim, et~al.
\newblock Seamless: Multilingual expressive and streaming speech translation.
\newblock {\em arXiv preprint arXiv:2312.05187}, 2023.

\bibitem{multiwoz}
Pawe{\l} Budzianowski, Tsung-Hsien Wen, Bo-Hsiang Tseng, I{\~n}igo Casanueva, Stefan Ultes, Osman Ramadan, and Milica Ga{\v{s}}i{\'c}.
\newblock {M}ulti{WOZ} - a large-scale multi-domain {W}izard-of-{O}z dataset for task-oriented dialogue modelling.
\newblock In Ellen Riloff, David Chiang, Julia Hockenmaier, and Jun{'}ichi Tsujii, editors, {\em Proceedings of the 2018 Conference on Empirical Methods in Natural Language Processing}, pages 5016--5026, Brussels, Belgium, October-November 2018. Association for Computational Linguistics.

\bibitem{byrne-etal-2019-taskmaster}
Bill Byrne, Karthik Krishnamoorthi, Chinnadhurai Sankar, Arvind Neelakantan, Ben Goodrich, Daniel Duckworth, Semih Yavuz, Amit Dubey, Kyu-Young Kim, and Andy Cedilnik.
\newblock Taskmaster-1: Toward a realistic and diverse dialog dataset.
\newblock In Kentaro Inui, Jing Jiang, Vincent Ng, and Xiaojun Wan, editors, {\em Proceedings of the 2019 Conference on Empirical Methods in Natural Language Processing and the 9th International Joint Conference on Natural Language Processing (EMNLP-IJCNLP)}, pages 4516--4525, Hong Kong, China, November 2019. Association for Computational Linguistics.

\bibitem{carletta2005ami}
Jean Carletta, Simone Ashby, Sebastien Bourban, Mike Flynn, Ma{\"e}l Guillemot, Thomas Hain, Jaroslav Kadlec, Vasilis Karaiskos, Wessel Kraaij, Melissa Kronenthal, Guillaume Lathoud, Mike Lincoln, Agnes Lisowska, Iain~A. McCowan, Wilfried Post, Dennis Reidsma, and Pierre Wellner.
\newblock The ami meeting corpus: A pre-announcement.
\newblock In {\em Machine Learning for Multimodal Interaction: Second International Workshop, MLMI 2005}, 2005.

\bibitem{chang22_interspeech}
Shuo-Yiin Chang, Bo~Li, Tara Sainath, Chao Zhang, Trevor Strohman, Qiao Liang, and Yanzhang He.
\newblock {Turn-Taking Prediction for Natural Conversational Speech}.
\newblock In {\em {Interspeech 2022}}, pages 1821--1825, 2022.

\bibitem{chang2019joint}
Shuo-Yiin Chang, Rohit Prabhavalkar, Yanzhang He, Tara~N Sainath, and Gabor Simko.
\newblock Joint endpointing and decoding with end-to-end models.
\newblock In {\em ICASSP 2019-2019 IEEE International Conference on Acoustics, Speech and Signal Processing (ICASSP)}, pages 5626--5630. IEEE, 2019.

\bibitem{chen2021gigaspeech}
Guoguo Chen, Shuzhou Chai, Guan-Bo Wang, Jiayu Du, Wei-Qiang Zhang, Chao Weng, Dan Su, Daniel Povey, Jan Trmal, Junbo Zhang, Mingjie Jin, Sanjeev Khudanpur, Shinji Watanabe, Shuaijiang Zhao, Wei Zou, Xiangang Li, Xuchen Yao, Yongqing Wang, Zhao You, and Zhiyong Yan.
\newblock Gigaspeech: An evolving, multi-domain asr corpus with 10,000 hours of transcribed audio.
\newblock In {\em Interspeech 2021}, pages 3670--3674, 2021.

\bibitem{cieri2004fisher}
Christopher Cieri, David Graff, Owen Kimball, Dave Miller, and Kevin Walker.
\newblock Fisher english training speech part 1 speech, 2004.
\newblock LDC2004S13.

\bibitem{close2025whisqa}
George Close, Kris Hong, Thomas Hain, and Stefan Goetze.
\newblock Whisqa: Non-intrusive speech quality prediction using whisper encoder features.
\newblock In {\em International Conference on Speech and Computer}, pages 39--51. Springer, 2025.

\bibitem{defossez2024moshi}
Alexandre D{\'e}fossez, Laurent Mazar{\'e}, Manu Orsini, Am{\'e}lie Royer, Patrick P{\'e}rez, Herv{\'e} J{\'e}gou, Edouard Grave, and Neil Zeghidour.
\newblock Moshi: a speech-text foundation model for real-time dialogue.
\newblock {\em arXiv preprint arXiv:2410.00037}, 2024.

\bibitem{Desplanques_2020}
Brecht Desplanques, Jenthe Thienpondt, and Kris Demuynck.
\newblock Ecapa-tdnn: Emphasized channel attention, propagation and aggregation in tdnn based speaker verification.
\newblock In {\em {Interspeech 2020}}, page 3830–3834. ISCA, Oct 2020.

\bibitem{durai2025improving}
Karthik~Pandia Durai, Jeena Prakash, Manickavela Arumugam, Kadri Hacioglu, S~Pavankumar Dubagunta, Andreas Stolcke, Shankar Venkatesan, Aravind Ganapathiraju, et~al.
\newblock Improving endpoint detection in end-to-end streaming asr for conversational speech.
\newblock {\em arXiv preprint arXiv:2505.17070}, 2025.

\bibitem{ekstedt22_interspeech}
Erik Ekstedt and Gabriel Skantze.
\newblock {Voice Activity Projection: Self-supervised Learning of Turn-taking Events}.
\newblock In {\em {Interspeech 2022}}, pages 5190--5194, 2022.

\bibitem{ferrer2003prosody}
Luciana Ferrer, Elizabeth Shriberg, and Andreas Stolcke.
\newblock A prosody-based approach to end-of-utterance detection that does not require speech recognition.
\newblock In {\em 2003 IEEE International Conference on Acoustics, Speech, and Signal Processing, 2003. Proceedings.(ICASSP'03).}, volume~1, pages I--I. IEEE, 2003.

\bibitem{godfrey1993switchboard}
John~J. Godfrey and Edward Holliman.
\newblock Switchboard-1 release 2, 1993.
\newblock LDC97S62.

\bibitem{gulati2020conformer}
Anmol Gulati, James Qin, Chung-Cheng Chiu, Niki Parmar, Yu~Zhang, Jiahui Yu, Wei Han, Shibo Wang, Zhengdong Zhang, Yonghui Wu, and Ruoming Pang.
\newblock Conformer: Convolution-augmented transformer for speech recognition.
\newblock In {\em Interspeech 2020}, pages 5036--5040, 2020.

\bibitem{heldner2011very}
Mattias Heldner, Jens Edlund, Anna Hjalmarsson, and Kornel Laskowski.
\newblock Very short utterances and timing in turn-taking.
\newblock In {\em Interspeech}, pages 2837--2840, 2011.

\bibitem{hu2026qwen3ttstechnicalreport}
Hangrui Hu, Xinfa Zhu, Ting He, Dake Guo, Bin Zhang, Xiong Wang, Zhifang Guo, Ziyue Jiang, Hongkun Hao, Zishan Guo, Xinyu Zhang, Pei Zhang, Baosong Yang, Jin Xu, Jingren Zhou, and Junyang Lin.
\newblock Qwen3-tts technical report, 2026.

\bibitem{janin2003icsi}
Adam Janin, Don Baron, Jane Edwards, Dan Ellis, David Gelbart, Nelson Morgan, Barbara Peskin, Thilo Pfau, Elizabeth Shriberg, Andreas Stolcke, and Chuck Wooters.
\newblock The icsi meeting corpus.
\newblock In {\em Proceedings of the IEEE International Conference on Acoustics, Speech, and Signal Processing (ICASSP 2003)}, pages I--364--I--367, 2003.

\bibitem{jiang2026turnbench}
Freeman Jiang, Ramon Sanabria, Soham Deshmukh, Bandhav Veluri, Simon Michael~Vuch Williams, Elliott~K Suen, Garreth Lee, Kevin~Yoonho Choi, Takuya Umeki, Riku Kubo, et~al.
\newblock Turnbench: A multi-domain benchmark for turn-taking dynamics in spoken dialogue.
\newblock {\em arXiv preprint arXiv:2608.25218}, 2026.

\bibitem{li2025easyturnintegratingacoustic}
Guojian Li, Chengyou Wang, Hongfei Xue, Shuiyuan Wang, Dehui Gao, Zihan Zhang, Yuke Lin, Wenjie Li, Longshuai Xiao, Zhonghua Fu, and Lei Xie.
\newblock Easy turn: Integrating acoustic and linguistic modalities for robust turn-taking in full-duplex spoken dialogue systems, 2025.

\bibitem{livekit_eotbench_metrics}
{LiveKit}.
\newblock Eot-bench metrics implementation.
\newblock GitHub repository, 2026.
\newblock \texttt{eot\_harness/metrics.py}, accessed August 31, 2026.

\bibitem{maier2017towards}
Angelika Maier, Julian Hough, and David Schlangen.
\newblock Towards deep end-of-turn prediction for situated spoken dialogue systems.
\newblock {\em Proceedings of INTERSPEECH 2017}, 2017.

\bibitem{masumura2018neural}
Ryo Masumura, Tomohiro Tanaka, Atsushi Ando, Ryo Ishii, Ryuichiro Higashinaka, and Yushi Aono.
\newblock Neural dialogue context online end-of-turn detection.
\newblock In {\em Proceedings of the 19th Annual SIGdial Meeting on Discourse and Dialogue}, pages 224--228, 2018.

\bibitem{Speculative_End_Turn_Detector}
Hyunjong Ok, Suho Yoo, and Jaeho Lee.
\newblock Speculative end-turn detector for efficient speech chatbot assistant.
\newblock In {\em Proceedings of the 64th Annual Meeting of the Association for Computational Linguistics (Volume 1: Long Papers)}, pages 45184--45197, 01 2026.

\bibitem{7178964}
Vassil Panayotov, Guoguo Chen, Daniel Povey, and Sanjeev Khudanpur.
\newblock Librispeech: An asr corpus based on public domain audio books.
\newblock In {\em 2015 IEEE International Conference on Acoustics, Speech and Signal Processing (ICASSP)}, pages 5206--5210, 2015.

\bibitem{radford2022robustspeechrecognitionlargescale}
Alec Radford, Jong~Wook Kim, Tao Xu, Greg Brockman, Christine McLeavey, and Ilya Sutskever.
\newblock Robust speech recognition via large-scale weak supervision, 2022.

\bibitem{raju2023two}
Anirudh Raju, Aparna Khare, Di~He, Ilya Sklyar, Long Chen, Sam Alptekin, Viet~Anh Trinh, Zhe Zhang, Colin Vaz, Venkatesh Ravichandran, et~al.
\newblock Two-pass endpoint detection for speech recognition.
\newblock In {\em 2023 IEEE Automatic Speech Recognition and Understanding Workshop (ASRU)}, pages 1--8. IEEE, 2023.

\bibitem{raux2008optimizing}
Antoine Raux and Maxine Eskenazi.
\newblock Optimizing endpointing thresholds using dialogue features in a spoken dialogue system.
\newblock In {\em Proceedings of the 9th SIGdial Workshop on Discourse and Dialogue}, pages 1--10, 2008.

\bibitem{raux-eskenazi-2008-optimizing}
Antoine Raux and Maxine Eskenazi.
\newblock Optimizing endpointing thresholds using dialogue features in a spoken dialogue system.
\newblock In David Schlangen and Beth~Ann Hockey, editors, {\em Proceedings of the 9th {SIG}dial Workshop on Discourse and Dialogue}, pages 1--10, Columbus, Ohio, June 2008. Association for Computational Linguistics.

\bibitem{2023arXiv230505084R}
Dima {Rekesh}, Nithin {Rao Koluguri}, Samuel {Kriman}, Somshubra {Majumdar}, Vahid {Noroozi}, He~{Huang}, Oleksii {Hrinchuk}, Krishna {Puvvada}, Ankur {Kumar}, Jagadeesh {Balam}, and Boris {Ginsburg}.
\newblock {Fast Conformer with Linearly Scalable Attention for Efficient Speech Recognition}.
\newblock {\em arXiv e-prints}, page arXiv:2305.05084, May 2023.

\bibitem{shriberg2001ecology}
Elizabeth Shriberg.
\newblock To ``errrr'' is human: Ecology and acoustics of speech disfluencies.
\newblock {\em Journal of the International Phonetic Association}, 31(1):153--169, 2001.

\bibitem{spokenwoz_2024}
Shuzheng Si, Wentao Ma, Haoyu Gao, Yuchuan Wu, Ting-En Lin, Yinpei Dai, Hangyu Li, Rui Yan, Fei Huang, and Yongbin Li.
\newblock Spokenwoz: A large-scale speech-text benchmark for spoken task-oriented dialogue agents.
\newblock In A.~Oh, T.~Neumann, A.~Globerson, K.~Saenko, M.~Hardt, and S.~Levine, editors, {\em Advances in Neural Information Processing Systems}, volume~36, pages 39088--39118. Curran Associates, Inc., 2023.

\bibitem{skantze2021turn}
Gabriel Skantze.
\newblock Turn-taking in conversational systems and human-robot interaction: a review.
\newblock {\em Computer Speech \& Language}, 67:101178, 2021.

\bibitem{soltau-etal-2023-dstc}
Hagen Soltau, Izhak Shafran, Mingqiu Wang, Abhinav Rastogi, Wei Han, and Yuan Cao.
\newblock {DSTC}-11: Speech aware task-oriented dialog modeling track.
\newblock In Yun-Nung Chen, Paul Crook, Michel Galley, Sarik Ghazarian, Chulaka Gunasekara, Raghav Gupta, Behnam Hedayatnia, Satwik Kottur, Seungwhan Moon, and Chen Zhang, editors, {\em Proceedings of the Eleventh Dialog System Technology Challenge}, pages 226--234, Prague, Czech Republic, September 2023. Association for Computational Linguistics.

\bibitem{sztaho2023language}
D{\'a}vid Sztah{\'o} and Attila Fejes.
\newblock Effects of language mismatch in automatic forensic voice comparison using deep learning embeddings.
\newblock {\em Journal of Forensic Sciences}, 68(3):871--883, 2023.

\bibitem{tauroza1990speech}
Steve Tauroza and Desmond Allison.
\newblock Speech rates in british english.
\newblock {\em Applied Linguistics}, 11(1):90--105, March 1990.

\bibitem{udupa2025streaming}
Sathvik Udupa, Shinji Watanabe, Petr Schwarz, and Jan Cernocky.
\newblock Streaming endpointer for spoken dialogue using neural audio codecs and label-delayed training.
\newblock In {\em 2025 IEEE Automatic Speech Recognition and Understanding Workshop (ASRU)}, pages 1--8. IEEE, 2025.

\bibitem{vad_Zhang}
Yan Zhang, Zhen-min Tang, Yan-ping Li, and Yang Luo.
\newblock A hierarchical framework approach for voice activity detection and speech enhancement.
\newblock {\em The Scientific World Journal}, 2014(1):723643, 2014.

\end{thebibliography}

\clearpage
\section{Appendix}
\subsection{EOT-Bench Evaluation Protocol}
\label{app:eot_bench_eval}
The evaluation follows the implementation provided by LiveKit's
\textit{EOT-Bench} \cite{livekit_eotbench_metrics}. Its basic unit is a silence
span, identified by an utterance identifier and a span index. Each span is
labelled either \texttt{hold}, corresponding to an intermediate pause during
which the system should continue listening, or \texttt{eot}, corresponding to
a genuine end of turn. Hold spans are filtered according to the duration range
specified by the evaluation protocol, whereas EOT spans are retained.

For a confidence threshold $\theta$, the model firing time is the first time at
which the predicted EOT probability exceeds $\theta$:
\begin{equation}
    \tau_i(\theta)=\inf\{t:p_i(t)>\theta\},
\end{equation}
with $\tau_i(\theta)=+\infty$ if the threshold is never crossed. Let an action
delay $a$, which specifies the minimum silence duration that must elapse before the system is allowed to act on an EoT prediction. Then the effective action time is
\begin{equation}
    \widetilde{\tau}_i(\theta,a)
    =\max\left(a,\tau_i(\theta)\right).
\end{equation}

For a hold span $h$ of duration $D_h$, a cutoff occurs if the model acts before
the span ends or if the timeout $T$ expires first:
\begin{equation}
    C_h(\theta,a,T)
    =
    \mathbb{I}\left[
        D_h>T
        \;\lor\;
        \widetilde{\tau}_h(\theta,a)<D_h
    \right].
\end{equation}
The cutoff rate is computed over hold spans only:
\begin{equation}
    \mathrm{CutoffRate}(\theta,a,T)
    =
    \frac{1}{N_h}\sum_{h=1}^{N_h}C_h(\theta,a,T),
\end{equation}
where $N_h$ denotes the number of evaluated hold spans. Thus, a turn with
several intermediate pauses contributes several observations to this metric.

For an EoT span $e$, the assigned latency is the effective firing time if the
model fires before the timeout, and $T$ otherwise:
\begin{equation}
    L_e(\theta,a,T)
    =
    \begin{cases}
        \widetilde{\tau}_e(\theta,a),
        & \text{if } \widetilde{\tau}_e(\theta,a)\leq T,\\
        T,
        & \text{otherwise}.
    \end{cases}
\end{equation}
The mean EoT latency is computed over EoT spans:
\begin{equation}
    \mathrm{MeanLatency}(\theta,a,T)
    =
    \frac{1}{N_e}\sum_{e=1}^{N_e}L_e(\theta,a,T).
\end{equation}

The benchmark sweeps the threshold, action delay, and timeout, and each valid
triplet $(\theta,a,T)$ yields one operating point:
\begin{equation}
    \left(
        \mathrm{CutoffRate}(\theta,a,T),
        \mathrm{MeanLatency}(\theta,a,T)
    \right).
\end{equation}
The latency-cutoff trade-off is therefore obtained from a discrete set of
policies.

Note that the resulting operating points are not necessarily uniformly spaced along the
cutoff-rate axis. Indeed, although the policy parameters may be sampled on regular
grids, the cutoff rate is an empirical quantity computed from a finite set of
hold spans. For fixed temporal parameters, a span changes its cutoff status
only when the threshold crosses an observed model score. The cutoff rate is
therefore a stepwise function of the threshold, with possible plateaus and
abrupt jumps. If $N_h$ hold spans are evaluated, its changes occur in
increments of $1/N_h$, or in larger increments when several spans have
identical scores.

The timeout introduces a similar discreteness, since it affects the cutoff rate
only when it crosses observed span durations. In addition, in the streaming
setting, changing the threshold modifies the first threshold-crossing time and
can therefore affect both hold-span cutoffs and EoT latency. Different policy
triplets may consequently produce identical cutoff rates but different
latencies. Plateaus, repeated points, and non-uniform spacing are thus expected
consequences of the finite evaluation set and the discrete joint policy sweep.

\subsection{Speaker verification methodology}
\label{Speaker_verification_methodology}

Because the dataset is large, we sample up to 100 utterances per speaker per split. In addition, we keep only audio segments with duration $\geq 3$ seconds, as very short utterances generally degrade speaker verification reliability.

After embedding extraction, we construct 40{,}000 positive pairs and 40{,}000 negative pairs for each split pair (\textit{train-dev}, \textit{train-test}, \textit{dev-test}). Positive pairs are built from two utterances of the same speaker within the same split, while negative pairs are built from utterances of different speakers across the two splits. We then compute the Equal Error Rate (EER) and operating thresholds. Results are shown in \autoref{tab:split_pair_results}

\begin{table}[ht]
\centering
\caption{Per split-pair speaker verification calibration results}
\label{tab:split_pair_results}
\begin{tabular}{lrrrrr}
\hline
\textbf{Split pair} & \textbf{Pos mean} & \textbf{Neg mean} & \textbf{EER (\%)} & \textbf{Thr@EER} & \textbf{TPR (\%)} \\
\hline
train-dev  & 0.6696 & 0.1543 & 3.36 & 0.3601 & 94.71 \\
train-test & 0.6740 & 0.1509 & 3.54 & 0.3512 & 94.87 \\
dev-test   & 0.6755 & 0.1557 & 4.17 & 0.3455 & 94.09 \\
\hline
\end{tabular}
\end{table}

\subsection{Speech Synthesis with Qwen3-TTS}
\label{Qwen3_TTS_synthesis}

A necessary step in constructing a synthetic spoken version of the Taskmaster datasets is the selection of an appropriate text-to-speech (TTS) system. The TTS model had to satisfy several practical and methodological requirements.

First, the generated speech had to be of sufficiently high perceptual quality to approximate the interaction conditions of a modern voice assistant. Early experiments with XTTS\footnote{\href{https://huggingface.co/coqui/XTTS-v2}{https://huggingface.co/coqui/XTTS-v2}}, including manual inspection of hundreds of generated utterances, showed that its output quality was not sufficiently convincing for the present use case, especially with respect to the natural rendering of disfluencies. In contrast, Qwen3-TTS consistently produced more natural and intelligible speech, with noticeably better handling of hesitation phenomena and overall prosodic quality. Although this comparison was not conducted as a formal evaluation study, the difference was clear enough in practice to motivate the adoption of Qwen3-TTS for the full synthesis pipeline.

Second, the model had to support voice cloning or speaker conditioning in order to control speaker identity and avoid leakage effects across dataset splits. Qwen3-TTS-12Hz-1.7B-Base generates speech with a cloned voice and requires a reference audio recording plus its corresponding transcript.

Finally, the system had to be open-source and lightweight enough to be deployed at scale within the computational constraints of this work. The Qwen3-TTS 1.7B-parameter version remains computationally manageable for generating several hundred hours of speech with the resources available for this work.

\subsection{Filtering result}
\label{app:filtering_results}
\begin{figure}[ht]
    \centering
    \begin{subfigure}{0.48\textwidth}
        \centering
        \includegraphics[width=\linewidth]{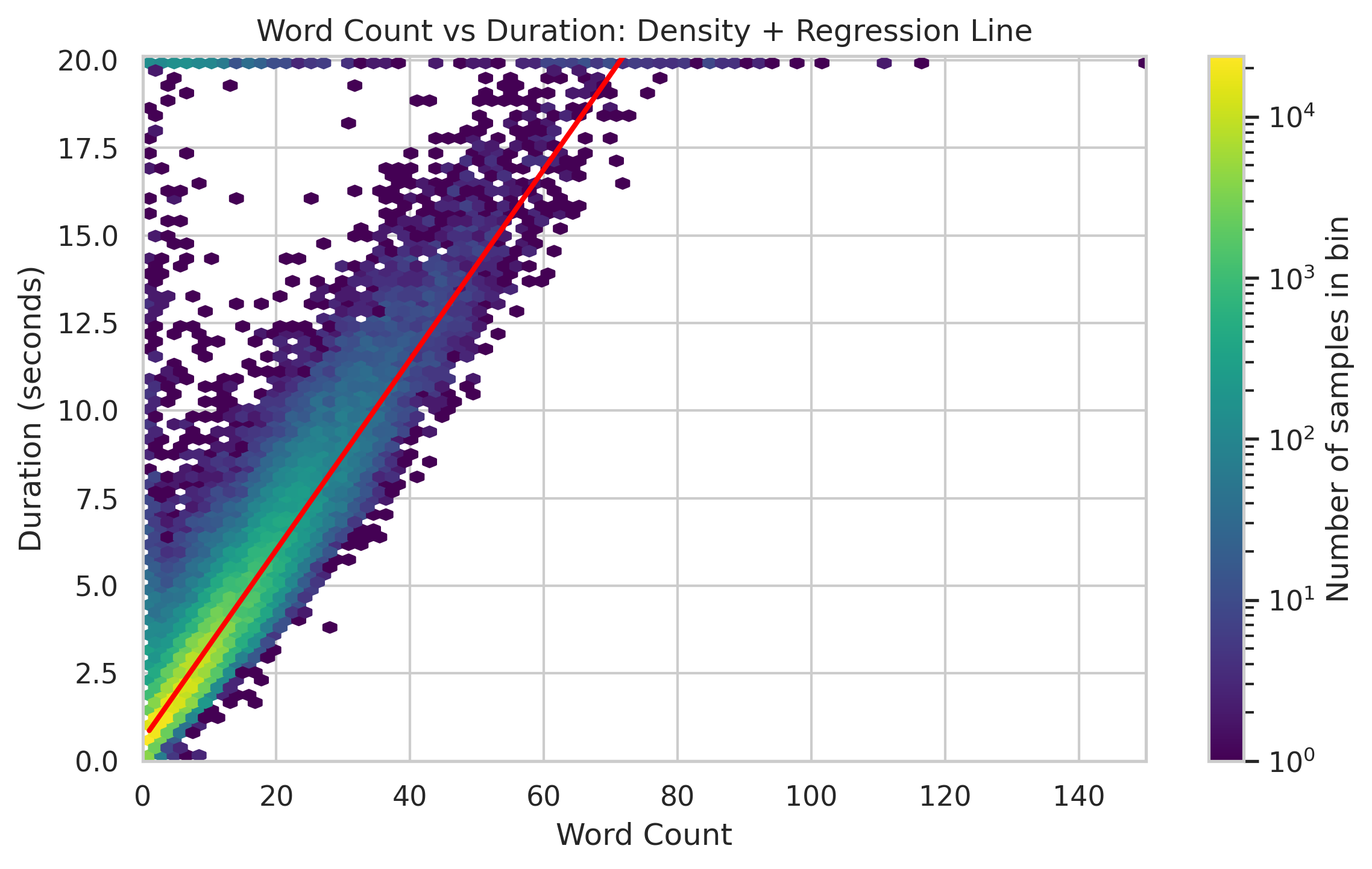}
        \caption{Entire raw dataset. Suspicious samples at the 20 second ceiling and 1 word count are visible.}
        \label{fig:wer_wordcount_whisper}
    \end{subfigure}
    \hfill
    \begin{subfigure}{0.48\textwidth}
        \centering
        \includegraphics[width=\linewidth]{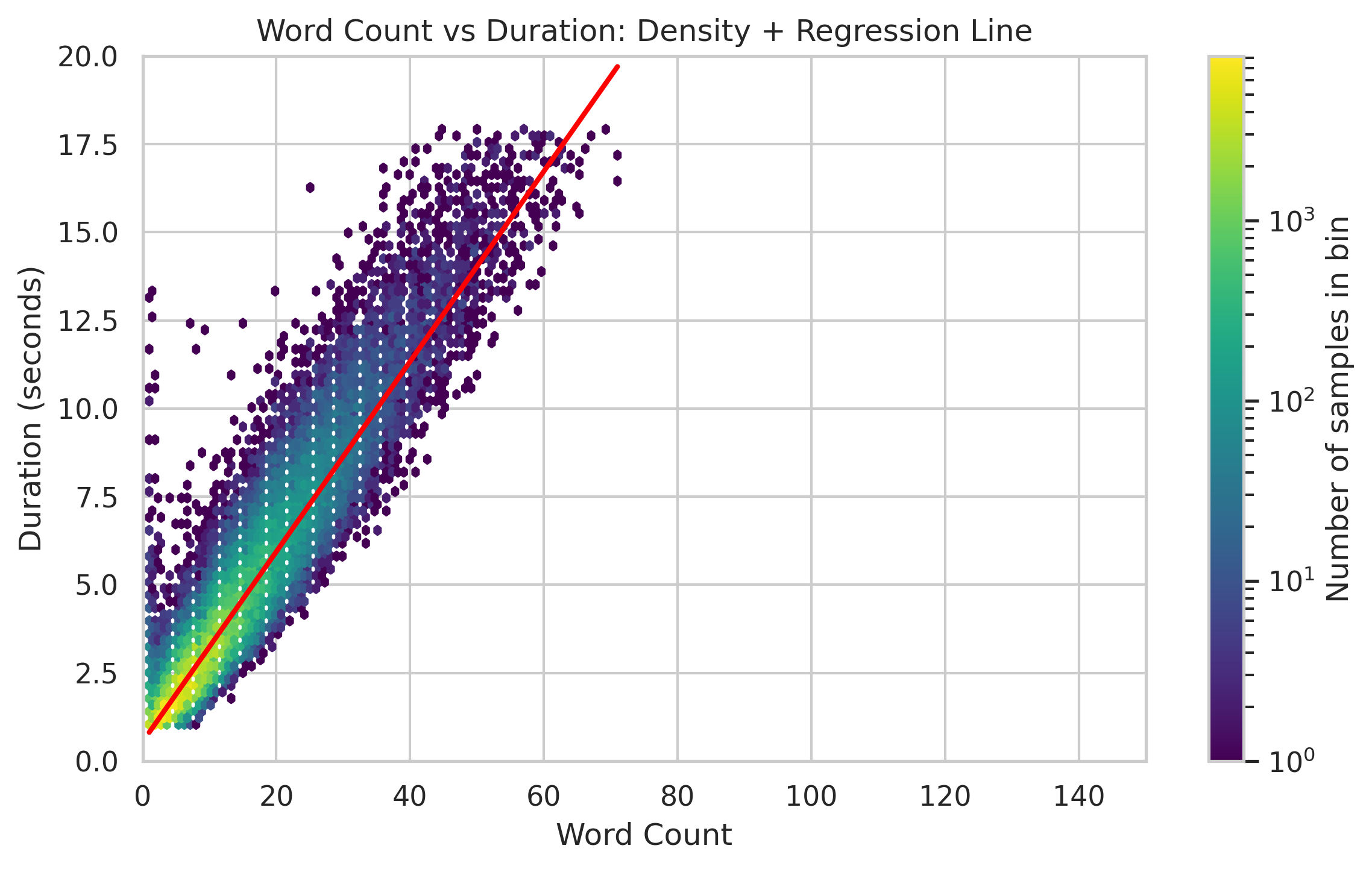}
        \caption{Entire curated dataset. Supicious samples at the 20 second ceiling and 1 word count are mostly removed.}
        \label{fig:w_count_duration_filtered_dataset}
    \end{subfigure}
    \caption{Word count and duration per sample.}
\end{figure}
\paragraph{Duration}
Figures~\ref{fig:wer_wordcount_whisper} and~\ref{fig:w_count_duration_filtered_dataset} show the relation between the number of words in the reference transcript and the duration of the synthesized audio. For better readability, the figure uses a density-based representation in logarithmic scale. Three main observations can be drawn from this analysis.

First, the red regression line indicates a stable positive relationship between transcript length and generated speech duration. The corresponding slope is consistent with an average speech rate of roughly three words per second, which is broadly plausible for English conversational speech \citep{tauroza1990speech}. This suggests that the majority of the generated utterances behave as expected.

Second, a dense horizontal band is visible near the maximum duration, largely independent of transcript length. This means that some short transcripts are associated with unusually long synthesized utterances, while some long transcripts appear compressed against the duration ceiling. The former cases are suggestive of synthesis failures or severe generation artifacts, whereas the latter may correspond to truncated realizations that could not be fully generated within the duration limit of 20 seconds.

Third, the figure reveals outliers, especially among short transcripts. In particular, some utterances containing only one or a few words have durations extending far beyond what would be expected under normal speech timing. These cases are again indicative of potentially abnormal generations.

\paragraph{Dual ASR Filtering}
\label{Dual_ASR_Filtering}
\begin{table}[ht]
\centering
\begin{tabular}{lrrrr}
\hline
\textbf{bin} & \textbf{Parakeet\_count} & \textbf{Parakeet\_percent} & \textbf{Whisper\_count} & \textbf{Whisper\_percent} \\
\hline
0-0.1   & 381845 & 69.57 & 413006 & 75.24 \\
0.1-0.2 & 58028  & 10.57 & 49938  & 9.10  \\
0.2-0.3 & 38968  & 7.10  & 30542  & 5.56  \\
0.3-0.5 & 27546  & 5.02  & 20731  & 3.78  \\
0.5-1.0 & 20524  & 3.74  & 16092  & 2.93  \\
1.0+    & 21985  & 4.01  & 18587  & 3.39  \\
\hline
\end{tabular}
\caption{WER Bin Distribution for Whisper-Large-V3 and Parakeet-CTC-1.1B on the raw TurnMaster dataset}
\label{tab:wer_bin_distribution}
\end{table}
The goal is to decide on a WER threshold that is selective enough to remove obvious synthesis failures while remaining conservative enough to preserve the bulk of the dataset, including moderately difficult but valid samples. To guide this choice \autoref{tab:wer_bin_distribution} reports the distribution of utterances across several WER bins for both ASR systems.

\end{document}